\documentclass{article}

\usepackage{arxiv}
\usepackage[numbers,sort,compress]{natbib}
\usepackage[utf8]{inputenc} 
\usepackage[T1]{fontenc}    
\usepackage{hyperref}       
\usepackage{url}            
\usepackage{longtable}
\usepackage{booktabs}       
\usepackage{amsfonts}       
\usepackage{makecell}
\usepackage{multirow}
\usepackage{booktabs}
\usepackage{graphicx}

\usepackage{amssymb}
\usepackage{microtype}      
\usepackage{lipsum}		
\usepackage{graphicx}
\usepackage{float}
\usepackage{algorithm}
\usepackage{algpseudocode}
\usepackage{adjustbox}
\usepackage{subcaption}
\usepackage{mathtools}
\usepackage[capitalize,noabbrev]{cleveref}
\usepackage{doi}
\usepackage{multirow}
\usepackage{amsmath}
\usepackage[table,dvipsnames]{xcolor}
\usepackage{amsthm}
\usepackage{framed}
\usepackage{textcomp}
\newtheorem{theorem}{Theorem}

\newtheorem{lemma}{Lemma}
\newtheorem{corollary}{Corollary}

\newtheorem{remark}{Remark}[section]

\definecolor{shadecolor}{HTML}{E2E8F0}
\newcommand{\shadeStatement}[1]{%
  \AddToHook{env/#1/before}{\begin{shaded}}%
  \AddToHook{env/#1/after}{\end{shaded}}%
}
\shadeStatement{theorem}
\shadeStatement{lemma}
\shadeStatement{proposition}
\shadeStatement{corollary}

\definecolor{citeblue}{RGB}{0,90,180}
\definecolor{bestgreen}{RGB}{220,240,220}
\definecolor{failred}{RGB}{255,220,220}

\hypersetup{
    colorlinks=true,
    citecolor=citeblue,
    linkcolor=Maroon,
    urlcolor=Maroon
}

\title{Linear Attention Is Not All You Need:\\ Rethinking Field Memory for Stochastic PDEs}

\author{Bingcheng Hu \\
	Department of Mathematics\\
	Shanghai Normal University\\
	Shanghai, China \\
	\And
	Bingqian Jiang \\
	Department of Mathematics\\
	Shanghai Normal University\\
	Shanghai, China \\
	\And
	Zhaoxiang Li \thanks{Corresponding author,
		email: \texttt{zxli@shnu.edu.cn}}\\
	Department of Mathematics\\
	Shanghai Normal University\\
	Shanghai, China \\
}

\date{}

\renewcommand{\shorttitle}{Linear Attention Is Not All You Need: Rethinking Field Memory for Stochastic PDEs}

\hypersetup{
pdftitle={Linear Attention Is Not All You Need: Rethinking Field Memory for Stochastic PDEs},
pdfsubject={q-bio.NC, q-bio.QM},
pdfauthor={Bingcheng Hu, Bingqian Jiang, Zhaoxiang Li},
pdfkeywords={Stochastic partial differential equations, Neural operators, Physics-guided learning, Segment memory, Linear attention, Residual correction},
}

\begin{document}
\maketitle

\begin{abstract}
Learning solution operators for stochastic partial differential equations (SPDEs) requires capturing the accumulated effects of nonlinear interactions over time. While linear attention enables efficient memory aggregation, instantaneous field associations may fail to capture interactions between consecutive observations. We show that, even under piecewise linear interpolation, such associations overlook a correction term arising from the joint variations of interacting fields. Motivated by this observation, we propose the Physics-guided Segment Memory Operator (PSMO), which constructs memory from temporal segments of physical response fields. PSMO exploits the governing equations to obtain a physics-based approximation and learns the remaining residual through an attention-free memory mechanism. We further establish error bounds, stability estimates, and sufficient conditions for convergence. Across seven SPDEBench configurations, PSMO reduces relative $L^2$ errors by 5.49\%--98.80\% compared with the strongest available baselines while achieving the shortest training time per epoch on six configurations. These results highlight the importance of explicitly representing evolving physical interactions in stochastic operator learning. More broadly, our work offers a new perspective on memory design for scientific machine learning, suggesting that the physical structure of evolving systems can inform what information should be retained and how it should be represented.
\end{abstract}


\addtocontents{toc}{\protect\setcounter{tocdepth}{-1}}

\section{Introduction}

\subsection{Background and Motivation}
Stochastic partial differential equations (SPDEs) provide a fundamental mathematical framework for describing the evolution of spatially distributed systems subject to random perturbations, with widespread applications in fluid dynamics, statistical physics, and materials science \cite{atzberger2007stochastic,kramer2008foundations,kardar1986dynamic}. Unlike deterministic PDEs, whose solutions are determined by prescribed initial and boundary conditions and deterministic forcing, SPDEs exhibit distinct solution trajectories under different realizations of the stochastic driving process, even when starting from the same initial state \cite{lord2014introduction,klioba2025pathwise}. Resolving such stochastic dynamics through conventional numerical methods can be computationally demanding, particularly when repeated simulations over numerous realizations of randomness are required \cite{giles2015multilevel,barth2013multilevel,cornalba2025multilevel}. Stochastic operator learning offers an alternative computational paradigm by approximating the mapping from initial conditions and stochastic driving paths to the corresponding spatiotemporal solution trajectories, thereby amortizing the computational cost of repeated numerical simulations \cite{salvi2022neural,kovachki2023neural}.

A defining feature of stochastic field evolution is that the influence of past interactions persists through physical propagation \cite{da2014stochastic,jentzen2010taylor}. As revealed by the mild formulation of SPDEs, the solution at a given time incorporates the accumulated effects of nonlinear interactions and stochastic forcing, modulated by the underlying linear evolution operator \cite{lord2013stochastic,jentzen2011higher}. This structure suggests a natural connection between stochastic operator learning and memory mechanisms in sequence modeling. In particular, linear attention provides an efficient means of encoding historical information through associative memory \cite{katharopoulos2020transformers,schlag2021linear}. However, unlike conventional token sequences, evolving physical fields possess an intrinsic spatiotemporal structure, with spatially distributed quantities interacting continuously over time. Efficient memory accumulation alone does not ensure that the stored information adequately represents the underlying physical evolution. This observation raises a more fundamental question: \emph{what constitutes a meaningful unit of memory for evolving physical fields?}

To answer this question, we distinguish between the accumulation of instantaneous field associations and the integration of evolving field interactions. Although physical fields are typically observed at discrete time levels, the underlying dynamics unfold over the intervals between consecutive observations \cite{bermejo2024thermodynamics,soto2024complete}. Even under piecewise linear interpolation, the integrated interaction between two evolving fields cannot, in general, be recovered solely from their instantaneous associations at the endpoints. Consequently, information may already be lost during memory construction, irrespective of how effectively the resulting memory is accumulated or retrieved. This observation motivates a shift from individual field snapshots to temporal segments as the fundamental units of memory. However, such a shift leaves open another question: \emph{which field interactions are worth remembering?} The governing equations themselves provide a natural answer. By exploiting the structure of the underlying dynamics, we can construct a physics-based approximation to the solution while simultaneously obtaining intermediate response fields with explicit physical interpretations. The interactions among these fields over consecutive time intervals provide meaningful representations of the evolving dynamics, allowing memory to focus on learning the residual dynamics that remain unresolved by the physical approximation.

\subsection{Related Work}

\paragraph{Neural operators for stochastic dynamics.}
Neural operators, such as DeepONet \cite{lu2021learning} and FNO \cite{li2021fourier}, have demonstrated considerable success in learning solution operators for deterministic PDEs. Extending these methods to SPDEs introduces additional challenges due to the irregularity of stochastic forcing and its nonlinear interactions with evolving fields. Neural SPDEs \cite{salvi2022neural} address these challenges by jointly parameterizing the dependence of solutions on initial conditions and driving noise through spectral computations. More recently, SPDEBench \cite{2026spdebench} provides a unified framework for evaluating neural operators across diverse stochastic systems. These developments highlight the importance of incorporating the underlying physical structure into stochastic operator learning. Despite these advances, an important question remains regarding how the interactions between stochastic forcing and evolving physical fields should be explicitly represented within the learned operator. This question motivates a closer examination of the physical structure underlying stochastic evolution.

\paragraph{Physics-guided operator learning.}
Incorporating physical knowledge into neural operators has emerged as a promising strategy for improving predictive accuracy and generalization \cite{li2024physics,mandl2026physics}. Physics-informed approaches integrate governing equations into training objectives or embed numerical integration schemes into operator architectures. Inspired by classical numerical discretizations, FINO \cite{cheng2025pde} introduces learnable finite-difference stencils to capture local physical interactions. A closely related line of research combines conventional numerical solvers with learned correction mechanisms to compensate for unresolved dynamics and numerical errors \cite{um2020solver,wei2026inc}. Recent developments further extend this paradigm to operator learning by decomposing the target operator into a physics-based prior and a learnable correction operator \cite{ma2026physics}. For SPDEs, NORS \cite{hu2022neural} exploits regularity structures to construct informative features from stochastic forcing, while DLR-Net \cite{gong2023deep} incorporates regularity-based feature construction into latent representations. While existing approaches exploit physical knowledge for feature construction and residual correction, comparatively little attention has been devoted to how intermediate physical responses interact between consecutive time levels and how these interactions can inform the construction of memory for stochastic operator learning.

\paragraph{Attention and memory mechanisms.}
Attention mechanisms \cite{vaswani2017attention} have been widely adopted in operator learning to capture nonlocal dependencies in physical systems. Galerkin Transformer \cite{cao2021choose} establishes a connection between linear attention and Galerkin projection, providing a mathematical interpretation of attention-based operator learning. ViTO \cite{ovadia2024vito} integrates vision transformers with a U-Net architecture for solving inverse PDE problems. Transolver \cite{pmlr-v235-wu24r,luotransolver++} further introduces Physics-Attention, which adaptively groups spatial points into learnable slices to capture intrinsic physical correlations. More recently, TANO \cite{song2027time} explicitly models temporal interactions among multiscale spatial features. From a memory perspective, linear attention admits an interpretation as associative memory through the accumulation of key--value outer products, enabling efficient processing of long sequences \cite{schlag2021linear}. Beyond attention, MNO \cite{cheng2026mamba} exploits structured state-space models to capture long-range dependencies with linear computational complexity. These advances offer different strategies for aggregating and propagating information. A complementary question, however, concerns what information should be retained before temporal aggregation. In this work, we investigate this question from the perspective of evolving physical fields, explicitly encoding interactions over temporal segments to preserve information that may be lost in instantaneous field associations.

\begin{figure}[t]
    \centering
    \includegraphics[width=1\textwidth]{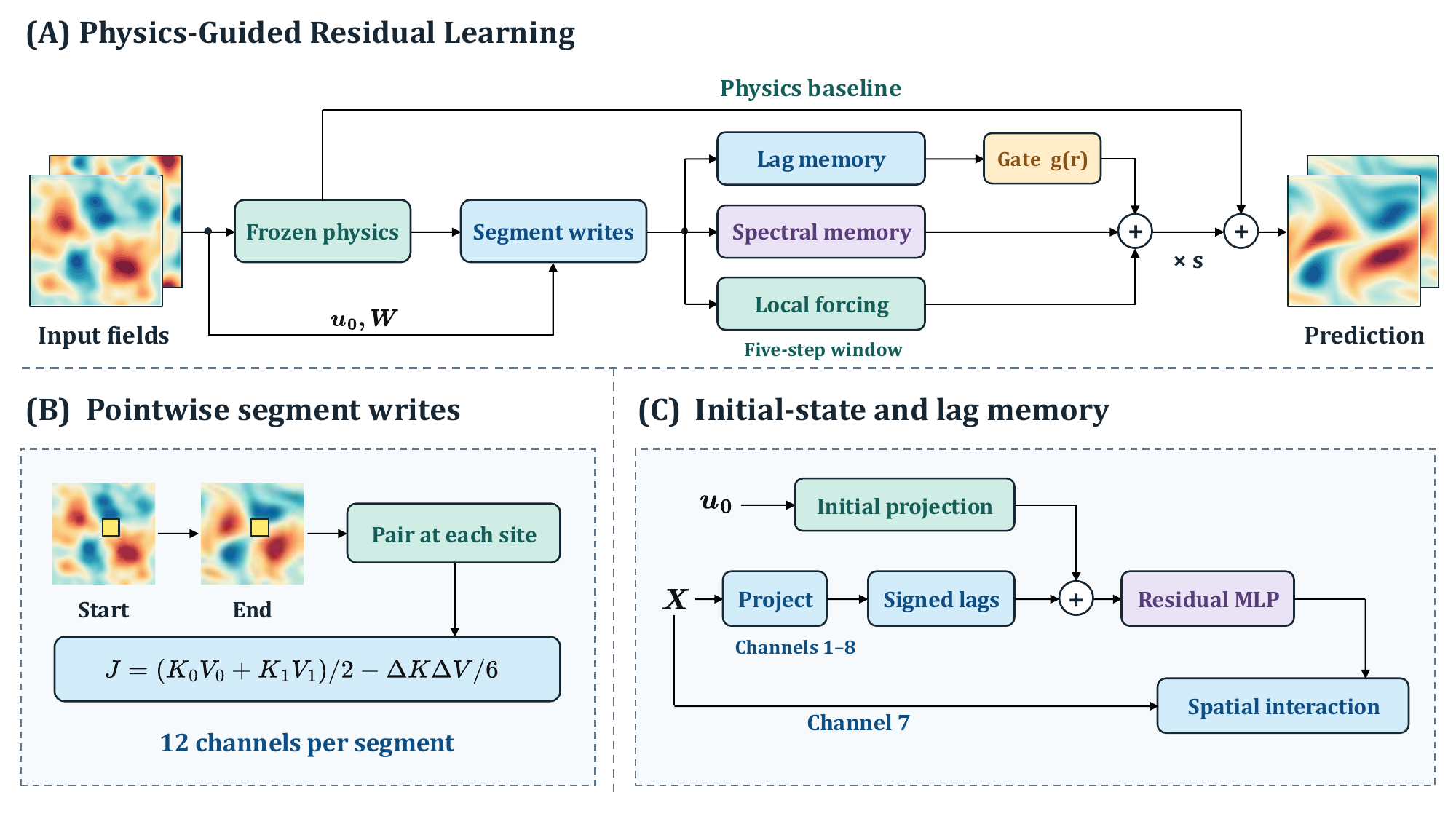}
    \caption{Overview of the PSMO framework. (A) A frozen physics baseline is corrected by three complementary branches: lag memory, spectral memory, and local forcing. (B) Pointwise segment writes integrate interactions between consecutive temporal endpoints into a 12-channel segment representation. (C) Initial-state and lag memory combine the projected initial state with signed temporal lags, followed by nonlinear transformation and spatial interaction.}
    \label{fig:teaser}
\end{figure}

\subsection{Main Contributions}
The preceding observations suggest that the effectiveness of memory in stochastic operator learning depends critically on what is retained before temporal aggregation. This perspective leads us to reconsider both the fundamental unit of memory and the physical information it should encode. To this end, we propose \textbf{Physics-guided Segment Memory Operator (PSMO)}, a neural operator framework that constructs memory from interactions between evolving physical fields and exploits the resulting representations to correct a physics-based approximation, as illustrated in Figure~\ref{fig:teaser}. Our main contributions are summarized as follows.
\begin{itemize}
    \item We identify a fundamental limitation of instantaneous field associations in representing interactions over temporal intervals. By deriving an exact decomposition of integrated field associations under piecewise linear interpolation, we reveal the contribution of joint field variations and introduce a segment-wise representation that explicitly preserves this information.
    \item We exploit the mild formulation of SPDEs to derive a hierarchy of nonlinear response fields through a truncated expansion. These fields serve a dual purpose, providing an explicit approximation to the solution and physically meaningful intermediate representations whose interactions guide memory construction.
    \item We develop a memory mechanism that integrates nonlinear lag memory, spectral memory, and local forcing correction to capture complementary aspects of the unresolved dynamics. This formulation enables the learned operator to account for temporal dependencies, frequency-dependent propagation, and local stochastic fluctuations without explicit query--key interactions.
    \item We establish a worst-case lower bound on the representation error of rules relying solely on endpoint products and quantify how segment approximation errors propagate to the predicted solution. We further derive stability estimates for the proposed framework and establish sufficient conditions for convergence under discretization refinement.
\end{itemize}

\subsection{Organization}
The remainder of this paper is organized as follows. Section~\ref{sec:pre} introduces the mathematical foundations of stochastic operator learning and revisits linear attention from a field-based perspective. Section~\ref{sec:method} presents the proposed PSMO framework, including physics-based approximation, segment-wise memory construction, and residual correction. Section~\ref{sec:theory} provides a theoretical analysis of the approximation error, stability, and convergence of PSMO. Section~\ref{sec:exp} evaluates the proposed method through numerical experiments, ablation studies, and computational efficiency comparisons. Finally, Section~\ref{sec:conclusion} closes this paper. Besides, the Appendix provides additional information.

\section{Preliminaries: From Tokens to Fields} \label{sec:pre}
In this section, we establish the mathematical foundations of stochastic operator learning, examine the physical structure underlying stochastic evolution, and revisit linear attention from a field-based perspective.

\paragraph{Notation.}
Unless otherwise stated, $\|\cdot\|=\|\cdot\|_\infty$ denotes the supremum norm over all free indices or variables. On a grid, this is the largest absolute entry. For a time interval $I$, we write $\|v\|_I=\sup_{t\in I}\|v(t)\|$. For tuples we take the maximum of the component norms, and for linear and multilinear maps we use the induced operator norm. We write $\mathbb{E}[\cdot]$ for expectation and $\mathbb{E}_{\mathrm{tr}}[\cdot]$ for the empirical mean over training samples. Moreover, Appendix~\ref{app:notation} lists the main symbols and matrix dimensions.

\subsection{Learning Operators from Randomness}
We consider a class of SPDEs describing the evolution of a field $u(t,x)$ over a spatial domain $\Omega$ and the time interval $[0,T]$:
\begin{equation}
    \begin{cases} \mathrm{d}u(t) =\big(\mathcal{L}u(t)+\mathcal{N}(u(t))+f(t)\big)\mathrm{d}t +\sigma\,\mathrm{d}W(t),\\ u(0)=u_0, \end{cases}
\end{equation}
where $\mathcal{L}$ is a linear differential operator, $\mathcal{N}$ represents the nonlinear dynamics, $f$ denotes the deterministic forcing, and $W$ is a Wiener process with noise intensity controlled by $\sigma$. Unlike deterministic systems, whose evolution is determined by the initial condition and prescribed forcing, stochastic systems can produce distinct solution trajectories from the same initial condition under different realizations of the random driving process. The evolution of the field therefore depends not only on its initial state but also on the realization of the stochastic forcing.

Under appropriate well-posedness conditions, the initial field and a realization of the stochastic driving process uniquely determine the solution trajectory. This induces a path-dependent solution operator
\begin{equation}
    \mathcal{G}^{\dagger}: \mathcal{U}_0\times\mathcal{W} \longrightarrow\mathcal{U}, \quad (u_0,W)\mapsto u,
\end{equation}
where $\mathcal{U}_0$, $\mathcal{W}$, and $\mathcal{U}$ denote the spaces of admissible initial fields, stochastic driving paths, and solution trajectories, respectively. Rather than characterizing the probability distribution of the solution, we seek to approximate this operator, which maps individual realizations of randomness to their corresponding spatiotemporal fields.

To formulate a computational learning problem, we discretize the spatial domain at $N$ grid points and the temporal interval at $M+1$ time levels $t_n=nh$, where $h={T}/{M}$. Let $\mathbf{u}_n\in\mathbb{R}^{N}$ denote the discretized solution field and $\Delta\mathbf{W}_n=\mathbf{W}_{n+1}-\mathbf{W}_n$ the corresponding stochastic increment. We approximate $\mathcal{G}^{\dagger}$ at the discrete level by a parameterized operator
\begin{equation*}
    \mathcal{G}_{\theta}: \mathbb{R}^{N}\times\mathbb{R}^{M\times N} \longrightarrow\mathbb{R}^{M\times N},
\end{equation*}
such that
\begin{equation}\label{eq:operator}
    \widehat{\mathbf{u}}_{1:M} = \mathcal{G}_{\theta} \left(\mathbf{u}_0,\Delta\mathbf{W}_{0:M-1}\right) \approx \mathbf{u}_{1:M}.
\end{equation}
Given the initial field and the entire stochastic driving path on the discrete time grid, the operator predicts the complete solution trajectory in a single forward pass, without autoregressive time stepping. Rather than learning this mapping entirely from data, we first ask how much of it is already encoded in the governing equation.

\subsection{What Physics Already Knows}
The governing equation already provides a mathematical structure for the solution operator. Suppose that the linear operator $\mathcal{L}$ generates a strongly continuous semigroup $\mathcal{S}(t)=e^{t\mathcal{L}}$. Under suitable regularity and integrability conditions, the solution admits the mild formulation \cite{da2014stochastic}
\begin{equation}\label{eq:mild}
    u(t) =\mathcal{S}(t)u_0 +\int_0^t\mathcal{S}(t-s)f(s)\,\mathrm{d}s +\sigma\int_0^t\mathcal{S}(t-s)\,\mathrm{d}W(s) +\int_0^t\mathcal{S}(t-s)\mathcal{N}(u(s))\,\mathrm{d}s.
\end{equation}
The four terms describe the propagation of the initial field, the response to deterministic forcing, the stochastic convolution, and the accumulated nonlinear response, respectively. Although these contributions arise from different physical mechanisms, they share the same linear propagation operator, which determines how past contributions influence the present field.

To separate the contributions that are directly determined by the inputs from those that depend on the unknown solution, we define the linear response field
\begin{equation}\label{eq:linear}
    Z(t) =\mathcal{S}(t)u_0 +\int_0^t\mathcal{S}(t-s)f(s)\,\mathrm{d}s +\sigma\int_0^t\mathcal{S}(t-s)\,\mathrm{d}W(s),
\end{equation}
and introduce the response operator
\begin{equation}\label{eq:source}
    (\mathcal H b)(t)= \int_0^t\mathcal{S}(t-s)b(s)\,\mathrm{d}s.
\end{equation}
Here $(\mathcal H b)(t)$ denotes the response to the source $b$ evaluated at time $t$. The mild formulation can then be expressed compactly as
\begin{equation}\label{eq:split}
    u=Z+\mathcal H\bigl(\mathcal N(u)\bigr).
\end{equation}
This decomposition separates the stochastic evolution into an explicitly computable linear response and an implicit nonlinear response. While $Z$ is fully determined by the initial field, the prescribed forcing, and the linear dynamics, the nonlinear response depends on the evolving solution itself.

Although the nonlinear operator $\mathcal{N}$ is known, evaluating its accumulated response requires knowledge of the solution trajectory itself. Nevertheless, the known linear response and nonlinear structure provide a starting point for constructing a physics-guided approximation to the solution. More importantly, the integral formulation reveals an intrinsic temporal memory structure: the nonlinear contribution to the present field arises from the accumulation of past interactions propagated by $\mathcal{S}(t-s)$. This observation motivates a connection between physical evolution and learnable memory mechanisms.

\subsection{When Fields Become Memories}
The accumulation of past interactions in physical evolution bears a resemblance to the memory mechanism underlying linear attention \cite{katharopoulos2020transformers}. From a memory perspective, linear attention can be interpreted as a fast-weight mechanism that stores associations through additive outer products \cite{schlag2021linear}. Given a sequence of input tokens $\mathbf x_j\in\mathbb R^{d_x}$, $j=1,\ldots,M$, linear attention constructs queries, keys, and values of widths $d_k,d_k,d_v$, respectively, through the learned projections
\begin{equation}
    \mathbf{q}^{\rm tok}_j=\mathbf{W}_Q\mathbf{x}_j,\quad \mathbf{k}_j=\mathbf{W}_K\mathbf{x}_j,\quad \mathbf{v}_j=\mathbf{W}_V\mathbf{x}_j.
\end{equation}
In its unnormalized causal form, linear attention maintains an associative memory matrix
\begin{equation}
    \mathbf{M}^{\rm tok}_n =\sum_{j=1}^{n}\mathbf{k}_j\mathbf{v}_j^\top =\mathbf{M}^{\rm tok}_{n-1}+\mathbf{k}_n\mathbf{v}_n^\top,
\end{equation}
with $\mathbf{M}^{\rm tok}_0=\mathbf{0}$, and retrieves information through
\begin{equation}
    \mathbf{y}_n=(\mathbf{M}^{\rm tok}_n)^\top\mathbf{q}^{\rm tok}_n.
\end{equation}
From a memory perspective, linear attention consists of two fundamental operations: writing associations through outer products and reading accumulated information through query-dependent projections. This formulation provides a natural starting point for representing the history of an evolving physical system.

In stochastic operator learning, however, the input at each time level is not an individual token but a spatially distributed field. To extend the notion of associative memory to this setting, we consider spatially dependent key and value functions $\mathbf{k}_j:\Omega\to\mathbb{R}^{d_k}$ and $\mathbf{v}_j:\Omega\to\mathbb{R}^{d_v}$. The outer-product association is then integrated over the spatial domain to define a field-level memory write
\begin{equation}
    \mathbf{M}_j = \int_{\Omega} \mathbf{k}_j(x)\mathbf{v}_j(x)^\top \,\mathrm{d}\mu_\Omega(x),
\end{equation}
where $\mu_\Omega$ denotes a normalized spatial measure. On a discrete spatial grid, this integral is approximated by
\begin{equation}\label{eq:moment}
    \mathbf{M}_j = \mathbf{K}_j^\top\mathbf{D}_w\mathbf{V}_j,
\end{equation}
where $\mathbf{K}_j\in\mathbb{R}^{N\times d_k}$, $\mathbf{V}_j\in\mathbb{R}^{N\times d_v}$, and $\mathbf{D}_w=\operatorname{diag}(w_1,\ldots,w_N)$ contains the spatial quadrature weights. The resulting temporal memory is obtained by accumulating these spatial moments
\begin{equation}
    \mathbf{S}_n=\sum_{j=1}^{n}\mathbf{M}_j.
\end{equation}
This formulation replaces token-wise associations with field-wise associations, encoding spatial interactions at each time level before accumulating them along the temporal dimension.

The above formulation, however, constructs memory from instantaneous field associations, whereas physical interactions evolve continuously between consecutive observations. Consider two adjacent field snapshots at $t_j$ and $t_{j+1}$, with their corresponding memory writes
\begin{equation}\label{eq:endpoints}
    \mathbf{M}_j=\mathbf{K}_j^\top\mathbf{D}_w\mathbf{V}_j, \quad \mathbf{M}_{j+1} =\mathbf{K}_{j+1}^\top\mathbf{D}_w\mathbf{V}_{j+1}.
\end{equation}
Even under piecewise linear interpolation of the key and value fields, these two endpoint moments alone are insufficient to determine the integrated association
\begin{equation}\label{eq:integral}
    \int_{t_j}^{t_{j+1}} \mathbf{K}(t)^\top\mathbf{D}_w\mathbf{V}(t) \,\mathrm{d}t.
\end{equation}
The missing information lies in how the two fields vary jointly between consecutive time levels. Consequently, accumulating instantaneous field moments is not equivalent to integrating their evolving interactions. This distinction raises a natural question: \emph{should memory be constructed from individual field snapshots or from the interactions that unfold between them?}

\section{Methodology: From Fields to Segments} \label{sec:method}
In this section, we introduce the Physics-guided Segment Memory Operator (PSMO), which combines known physical dynamics with segment-wise representations and learnable memory. Rather than constructing memory from individual field snapshots, PSMO encodes interactions between consecutive fields and uses the resulting segment representations to correct a physics-based approximation of the solution.

\subsection{Physics as a Starting Point}
How much of the solution trajectory can we recover before learning begins? In Equation~\eqref{eq:mild}, the same semigroup propagates both the initial field and the contributions accumulated along the trajectory. At the discrete level, however, a field present at the beginning of a time interval and a source acting over that interval may enter the numerical scheme differently. We denote by $S$ the one-step propagation of an existing field and by $P$ the map applied to a source increment over one step. Both maps are fixed by the spatial and temporal discretizations of the governing equation.

We first discretize the two responses separately. The linear response in Equation~\eqref{eq:linear} starts from the initial field and receives both deterministic and stochastic forcing. The response to a prescribed source $b$ in Equation~\eqref{eq:source} starts from zero and receives only the contribution of $b$. For $0\leq n<M$, the corresponding recursions are
\begin{equation}\label{eq:propagation}
    \begin{alignedat}{2} &Z_{n+1} = S Z_n + P\big(hf_n+\sigma\Delta\mathbf W_n\big), \quad & Z_0 = \mathbf u_0,\\ &(\mathcal H_h b)_{n+1} = S(\mathcal H_h b)_n + hP b_n, \quad & (\mathcal H_h b)_0 = 0. \end{alignedat}
\end{equation}
Here $(\mathcal H_h b)_n$ is the response to $b$ at $t_n$. Consider the second recursion in Equation~\eqref{eq:propagation}. At the first step it gives $hPb_0$. At the second step this contribution becomes $hSPb_0$, to which we add $hPb_1$. Repeating the same argument yields
\begin{equation}\label{eq:history}
    (\mathcal H_h b)_n=h\sum_{j=0}^{n-1}S^{n-1-j}Pb_j.
\end{equation}
Thus a source at $t_j$ first enters the field at $t_{j+1}$ and undergoes $n-1-j$ further propagation steps before reaching $t_n$.

For the nonlinear source $b_j=\mathcal N(U_j)$, the sum in Equation~\eqref{eq:history} depends on the unknown trajectory $U$. To construct an approximation from $Z$, we introduce a formal parameter $\varepsilon$ in the discrete counterpart of Equation~\eqref{eq:split},
\begin{equation}\label{eq:formal}
    U_\varepsilon=Z+\varepsilon\mathcal H_h\bigl(\mathcal N(U_\varepsilon)\bigr).
\end{equation}
At $\varepsilon=0$, the nonlinear term in Equation~\eqref{eq:formal} vanishes and the entire trajectory reduces to $Z$. We therefore seek an expansion about $Z$ of the form
\begin{equation}\label{eq:series}
    U_\varepsilon=Z+\varepsilon A+\varepsilon^2 C+\varepsilon^3(D+E)+\cdots.
\end{equation}
The factor $\varepsilon$ outside $\mathcal H_h$ in Equation~\eqref{eq:formal} raises the order of each source term by one. To determine the field through order three, we therefore need the source only through order two. Substituting Equation~\eqref{eq:series} into the Taylor expansion of $\mathcal N$ at $Z$ gives
\begin{equation}\label{eq:taylor}
    \begin{aligned} \mathcal N(U_\varepsilon) &=\mathcal N(Z)+\mathcal N'(Z)(U_\varepsilon-Z) +\frac{1}{2}\mathcal N''(Z)(U_\varepsilon-Z,U_\varepsilon-Z)+\cdots\\ &=\mathcal N(Z)+\varepsilon\mathcal N'(Z)A +\varepsilon^2\bigl(\mathcal N'(Z)C+\frac{1}{2}\mathcal N''(Z)(A,A)\bigr)+\cdots. \end{aligned}
\end{equation}
Here $\mathcal N'(Z)A$ denotes the first derivative of $\mathcal N$ at $Z$ applied to the direction $A$, and $\mathcal N''(Z)(A,A)$ denotes the second derivative applied to $A$ in both arguments. We insert Equation~\eqref{eq:taylor} into Equation~\eqref{eq:formal} and compare powers of $\varepsilon$ with Equation~\eqref{eq:series}. By linearity of $\mathcal H_h$, each source term can be propagated separately. We denote the two contributions at order three by $D$ and $E$, obtaining
\begin{equation}\label{eq:responses}
    \begin{aligned} A&=\mathcal H_h\bigl(\mathcal N(Z)\bigr), & C&=\mathcal H_h\bigl(\mathcal N'(Z)A\bigr),\\ D&=\frac{1}{2}\mathcal H_h\bigl(\mathcal N''(Z)(A,A)\bigr), & E&=\mathcal H_h\bigl(\mathcal N'(Z)C\bigr). \end{aligned}
\end{equation}
In Equation~\eqref{eq:responses}, $A$ is obtained by evaluating the nonlinear source on the known trajectory $Z$. The change in this source along $A$ then generates $C$. At the next order, $D$ accounts for the second variation along $A$, while $E$ accounts for the first variation along $C$. Thus, once $A$ is available, we can compute $C$ and $D$ independently, followed by $E$.

Truncating Equation~\eqref{eq:series} after the cubic term and setting $\varepsilon=1$ yields the physics-based approximation
\begin{equation}\label{eq:baseline}
    B=Z+A+C+D+E.
\end{equation}
The order of truncation refers to the nonlinear contribution. It implies neither third-order accuracy in $h$ nor convergence of the formal series at $\varepsilon=1$. We therefore learn the discrepancy $\mathbf u_n-B_n$ from data. In constructing $B$, we have also obtained a sequence of intermediate fields with distinct physical meanings. Summing them into a single approximation obscures how each contribution evolves and how the fields interact between observations. We next consider which of these interactions to retain in memory.

\subsection{Segments as the Missing Link}
Consider the field-level memory write in Equation~\eqref{eq:moment}. How much of the integral in Equation~\eqref{eq:integral} can we recover from the endpoint moments in Equation~\eqref{eq:endpoints}? There are two ways to extend this association to the closed interval $[t_j,t_{j+1}]$. We may first form the associations at the two endpoints and interpolate the resulting moments. Alternatively, we may interpolate the two fields separately and form their association throughout the interval. Both constructions agree at the observation times. Whether they give the same accumulated memory depends on how the two fields evolve together.

Let $s=\frac{t-t_j}{h}$ and write $\Delta\mathbf K_j=\mathbf K_{j+1}-\mathbf K_j$, with the same convention for $\mathbf V$. Under linear interpolation, the key and value fields are given by
\begin{equation}\label{eq:interpolation}
    \mathbf K(s)=\mathbf K_j+s\Delta\mathbf K_j,\quad \mathbf V(s)=\mathbf V_j+s\Delta\mathbf V_j.
\end{equation}
Multiplying the two interpolants in Equation~\eqref{eq:interpolation} gives a quadratic polynomial in $s$. Its constant term is $\mathbf M_j$, and its quadratic coefficient is $\mathbf Q_j=\Delta\mathbf K_j^\top\mathbf D_w\Delta\mathbf V_j$. To identify the linear coefficient $\mathbf T_j$, we evaluate the polynomial at $s=1$. By Equation~\eqref{eq:endpoints}, we have
\begin{equation*}
    \mathbf M_{j+1}=\mathbf M_j+\mathbf T_j+\mathbf Q_j, \quad \mathbf T_j=\mathbf M_{j+1}-\mathbf M_j-\mathbf Q_j.
\end{equation*}
Substituting this expression into the polynomial gives the following decomposition into the interpolated moments and a correction for the joint increments.
\begin{equation}\label{eq:quadratic}
    \mathbf K(s)^\top\mathbf D_w\mathbf V(s)=\mathbf M_j+s\mathbf T_j+s^2\mathbf Q_j=(1-s)\mathbf M_j+s\mathbf M_{j+1}-s(1-s)\mathbf Q_j.
\end{equation}
Integrating Equation~\eqref{eq:quadratic} over the unit interval gives a weight of $\frac{1}{2}$ to each endpoint. Since $\int_0^1 s(1-s)\,\mathrm ds=\frac{1}{6}$, the average association is
\begin{equation}\label{eq:segment}
    \mathbf J_j =\int_0^1\mathbf K(s)^\top\mathbf D_w\mathbf V(s)\,\mathrm ds =\frac{\mathbf M_j+\mathbf M_{j+1}}{2} -\frac{1}{6}\Delta\mathbf K_j^\top\mathbf D_w\Delta\mathbf V_j.
\end{equation}
Changing variables back to $t=t_j+hs$ gives $h\mathbf J_j$ for the integral in Equation~\eqref{eq:integral}. The first term on the right-hand side of Equation~\eqref{eq:segment} averages the endpoint moments. The second term is a cross-temporal correction that couples changes in the key and value fields at each spatial location. It vanishes whenever either field remains constant over the segment.

\begin{remark}
	To see why the correction cannot in general be recovered from the two moments, consider a single spatial site with unit weight and scalar fields. Suppose that $(K_j,V_j)=(1,0)$ and $(K_{j+1},V_{j+1})=(0,1)$. Both endpoint products vanish, yet the interpolated product is $s(1-s)$, with average $\frac{1}{6}$. If instead the value field remains zero while the key follows the same path, the two endpoint products are unchanged and the average is zero. Thus, even access to both moments separately leaves the interaction undetermined. The distinction lies in which quantities are retained before temporal aggregation. The endpoint fields suffice to evaluate Equation~\eqref{eq:segment}, whereas their instantaneous associations alone need not suffice.
\end{remark}

For stochastic evolution, the governing equation suggests which fields to pair. A nonlinear source may involve the product of a field and its spatial derivative, or the contraction of two vector fields. In either case, the location of the interaction matters for predicting the spatial distribution of the residual. We therefore retain the spatial index and apply the scalar form of Equation~\eqref{eq:segment} at each grid point. For two factors $v$ and $g$, suppressing the spatial argument, we define
\begin{equation}\label{eq:pointwise}
    \mathcal J_n(v,g) =\int_0^1(v_n+s\Delta v_n)(g_n+s\Delta g_n)\,\mathrm ds =\frac{v_ng_n+v_{n+1}g_{n+1}}{2}-\frac{\Delta v_n\Delta g_n}{6}.
\end{equation}
This identity is exact for the chosen interpolants. It requires no time derivative of the driving path and makes no assumption that the unobserved path itself is linear. The matrix identity motivates the construction. PSMO evaluates these pointwise products directly, without forming spatial moment matrices or scanning them in either temporal direction.

\begin{table}[t]
\centering
\caption{Physical factors evaluated on the linear response $Z$. The common minus sign in Equation~\eqref{eq:pairs} is applied after pairing. Vector factors are paired componentwise. The coefficient $\beta_n$ is the time-dependent mass in Appendix~\ref{app:phi3}.}
\label{tab:factors}
\begin{tabular}{lcc}
\toprule
Equation & Physical factor $v$ & Response factor $g$\\
\midrule
KdV & $-6Z$ & $\partial_x Z$\\
NS & $\boldsymbol v(Z)$ & $\nabla Z$\\
$\Phi^4_1$ & $Z^2-3$ & $Z$\\
$\Phi^4_3$ & $Z_n^2-\beta_n$ & $Z_n$\\
KPZ & $-\frac{1}{2}\partial_x Z$ & $\partial_x Z$\\
\bottomrule
\end{tabular}
\end{table}

Applying Equation~\eqref{eq:pointwise} to each of $m$ pairs of physical factors $(v_a,g_a)$, we define
\begin{equation}\label{eq:pairs}
    \mathcal P_n=-\sum_{a=1}^m\mathcal J_n(v_a,g_a), \quad G=\frac{1}{\sqrt m}\sum_{a=1}^m g_a.
\end{equation}
The first quantity records the interaction between matching components before they are summed. We also pair $G$ with the accumulated driving field $\mathbf W_n=\sum_{j=0}^{n-1}\Delta\mathbf W_j$ through $\mathcal J_n(G,\mathbf W)$. This second interaction describes how the response factor varies jointly with the forcing along the segment. It is an average of interpolated products, distinct from the stochastic convolution already included in $Z$. Table~\ref{tab:factors} summarizes the factor choices and Appendix~\ref{app:physics} describes their discretization and the treatment of additive terms.

We associate each segment with its right endpoint and collect twelve channels at every spatial location. This gives
\begin{equation}\label{eq:channels}
    \begin{aligned} \mathbf X_{n+1}=\bigl(& \Delta\mathbf W_n,Z_{n+1},A_{n+1},C_{n+1}, \mathcal P_n,\mathcal J_n(G,\mathbf W),G_{n+1},B_{n+1},\\ &\Delta Z_n,\Delta A_n,\Delta C_n,\Delta(D+E)_n\bigr). \end{aligned}
\end{equation}
The sequence in Equation~\eqref{eq:channels} belongs to $\mathbb R^{M\times N\times12}$. The endpoint fields indicate how much of each response has accumulated, while the signed increments distinguish growth from decay at a given field value. For instance, two segments ending at the same $Z_{n+1}$ may approach it from opposite directions. Their increments distinguish these histories, and the product correction records how the change in one factor accompanies the change in the other. The representation thus preserves both the state reached at the end of a segment and the interactions leading to it.

\subsection{Memory as the Corrector}
The approximation $B_n$ in Equation~\eqref{eq:baseline} and the segment $\mathbf X_n$ in Equation~\eqref{eq:channels} describe different aspects of the same evolution. The former estimates the solution at $t_n$, while the latter records how the physical responses have changed over the preceding interval. An interaction that is poorly resolved on one segment may continue to influence the solution long after that segment has ended. To account for this dependence, we learn the residual from the sequence of segments through three parallel readouts. They describe the nonlinear dependence on past segments, the propagation of individual spatial frequencies, and the local response to the driving process. We denote the standardized segment and initial field by $\widetilde{\mathbf X}_n$ and $\widetilde{\mathbf u}_0$, respectively.

\paragraph{Nonlinear lag memory.}
Temporal convolution provides an alternative to attention for modeling long-range dependencies in sequential data \cite{gu2021efficiently}. Here, we directly learn signed lag kernels over the segment representations. We first project the first eight channels of each segment onto a common latent space of dimension $d_m$ and accumulate the resulting representations according to their temporal lags. Specifically, we set
\begin{equation}\label{eq:lags}
    \mathbf h_j=P_h\operatorname{vec}(\widetilde{\mathbf X}_j^{(1:8)}), \quad \mathbf m_n=\sum_{j=1}^{n}\mathbf L_{n-j}\odot\mathbf h_j +\mathbf I_n\odot P_0\widetilde{\mathbf u}_0,
\end{equation}
where $\odot$ denotes elementwise multiplication. For example, at $n=2$ the sum in Equation~\eqref{eq:lags} is $\mathbf L_1\odot\mathbf h_1+\mathbf L_0\odot\mathbf h_2$. At the next step, the weight on $\mathbf h_2$ changes from $\mathbf L_0$ to $\mathbf L_1$. Two segments separated from their respective prediction times by the same lag receive the same weight in that coordinate. The resulting temporal map is lower triangular and Toeplitz. Positive and negative coefficients allow contributions from different lags to reinforce or cancel one another, without imposing a normalization across time. PSMO learns these coefficients directly and does not evaluate query--key attention scores. The segment representations depend on the individual realization, whereas the lag weights are shared across realizations. The second term allows the influence of the initial field to vary with the elapsed time independently of the segment history.

To recover a spatial correction from this memory, we apply a residual multilayer perceptron and project its output back to the grid. We then couple the spatial variation of the resulting field to the current response factor through
\begin{equation}\label{eq:readout}
    \mathbf q_n=P_q\big(\mathbf m_n+\operatorname{MLP}(\mathbf m_n)\big), \quad R_n^{\mathrm{mem}}=\mathbf q_n+ P_oP_s\big((\mathcal D\mathbf q_n)\odot\widetilde{\mathbf X}_n^{(7)}\big).
\end{equation}
Here $\mathcal D$ takes spatial differences along the coordinate directions, and $P_s$ and $P_o$ project the product into the latent space and back. Since the seventh channel contains the normalized field $G_n$, the same variation in the retrieved field may give rise to different corrections depending on the physical state at the end of the segment.

\paragraph{Spectral memory.}
Spatial frequencies may also differ in how long they retain the influence of an earlier interaction. Fourier-space parameterizations provide an effective means of representing operators acting on spatial fields \cite{li2021fourier}. We extend this perspective to residual memory by assigning a temporal kernel to each spatial frequency. To model this dependence explicitly, we mix all twelve channels at each site into a scalar field $p_j=P_{\mathrm{spec}}\widetilde{\mathbf X}_j$. In Equation~\eqref{eq:lags}, each latent coordinate has a separate lag kernel. Here we assign a kernel to each spatial frequency $k$. We construct it from six shared temporal basis functions $\phi_b$ with mode-dependent complex coefficients $a_{bk}$,
\begin{equation}\label{eq:kernel}
    \kappa_k(\ell)=\sum_{b=1}^{6}a_{bk}\phi_b(\ell).
\end{equation}
Let $\mathcal F$ denote the spatial Fourier transform. For real fields we store $K_{\mathrm{fft}}$ modes and use the corresponding real inverse transform for reconstruction. A segment at $t_j$ contributes its Fourier coefficient $(\mathcal F p_j)(k)$ weighted by the kernel in Equation~\eqref{eq:kernel} at lag $n-j$. Summing over the available segments gives
\begin{equation}\label{eq:spectral}
    (\mathcal F R_n^{\mathrm{spec}})(k) =\sum_{j=1}^{n}\kappa_k(n-j)(\mathcal F p_j)(k).
\end{equation}
Thus each frequency can assign a different relative importance to the current segment, rapidly decaying contributions, and slowly varying components of the history using only six coefficients.

\paragraph{Local forcing readout.}
Finally, the stochastic increment enters the linear response directly and may also affect the residual over short time intervals. We retain a direct dependence on nearby increments through the local readout
\begin{equation}\label{eq:local}
    R_n^{\mathrm{loc}}=P_{\mathrm{loc}}\widetilde{\mathbf X}_n^{(1:8)} +\sum_{\ell=-2}^{2}d_\ell\widetilde{\mathbf X}_{n+\ell}^{(1)},
\end{equation}
where $P_{\mathrm{loc}}$ acts pointwise and entries outside $1,\ldots,M$ are set to zero. The sums in Equation~\eqref{eq:lags} and Equation~\eqref{eq:spectral} involve only segments up to $t_n$. The local window in Equation~\eqref{eq:local}, however, can access the next two forcing increments. This choice uses the availability of the prescribed driving path in the offline operator learning problem in Equation~\eqref{eq:operator}. No future solution fields enter the prediction.

\paragraph{Gated residual correction.}
The magnitude of the discrepancy left by the physical approximation varies across problems. Let $\mu_n$ denote the pointwise training mean of $\mathbf u_n-B_n$ and $s_{\rm res}$ the global root mean square of the centered residual. We combine the three corrections in these units to obtain
\begin{equation}\label{eq:prediction}
    \widehat{\mathbf u}_n=B_n+\mu_n+s_{\rm res}\big(R_n^{\mathrm{spec}}+R_n^{\mathrm{loc}}+\gamma(r)R_n^{\mathrm{mem}}\big), \quad \gamma(r)=\max\{10^{-4},\min\{3r,1\}^3\},
\end{equation}
where $r=\min\left\{1,{s_{\rm res}}/{\operatorname{RMS}(\mathbf u_{1:M})}\right\}$ is computed once from the training set. When the centered residual is small relative to the solution, the gate attenuates the nonlinear memory contribution. The spectral and local corrections retain the common residual scale $s_{\rm res}$. Appendix~\ref{app:architecture} gives the normalization, initialization, and computational cost of the three readouts.


\section{Further Theoretical Analysis}\label{sec:theory}

How much information do endpoint products lose, and how does that loss affect the prediction? We follow the error from a single segment through the readout and then study what happens as the grid is refined. We work pathwise on bounded sets. Constants may depend on the grid unless we explicitly require uniformity.

\subsection{The Price of Forgetting: Error Analysis}

Can any rule recover the interaction in Equation~\eqref{eq:pointwise} from just the two endpoint products?

\begin{lemma}[Endpoint-only representation error]\label{lem:forget}
Let $T_n=(v_ng_n+v_{n+1}g_{n+1})/2$. Then
\begin{equation*}
    |T_n-\mathcal J_n(v,g)|=\frac{|\Delta v_n\Delta g_n|}{6}.
\end{equation*}
For scalar factors, write $v=(v_n,v_{n+1})$ and $g=(g_n,g_{n+1})$. For any $a,b\ge0$, every rule $F_{\rm end}$ based only on the two endpoint products satisfies
\begin{equation*}
    \sup_{\|v\|\le a,\,\|g\|\le b} |F_{\rm end}(v_ng_n,v_{n+1}g_{n+1})-\mathcal J_n(v,g)|\ge \frac{ab}{3}.
\end{equation*}
Equality holds for $F_{\rm end}(p,q)=\frac{p+q}{3}$.
\end{lemma}
\begin{proof}
The identity follows from Equation~\eqref{eq:pointwise}. Start at $(a,b)$ and either stay there or end at $(-a,-b)$. Both paths give the same prediction $p=F_{\rm end}(ab,ab)$, but their averages are $J_1=ab$ and $J_2=ab\int_0^1(1-2s)^2\,\mathrm ds=\frac{ab}{3}$. Hence
\begin{equation*}
    \frac{2}{3} ab=|J_1-J_2|\le |J_1-p|+|p-J_2|\le 2\max_i|J_i-p|.
\end{equation*}
Conversely, expanding Equation~\eqref{eq:pointwise} shows that the proposed rule attains this bound,
\begin{equation*}
    \left|\mathcal J_n(v,g)-\frac{1}{3}(v_ng_n+v_{n+1}g_{n+1})\right| =\frac{1}{6}|v_ng_{n+1}+v_{n+1}g_n|\le \frac{ab}{3} .\qedhere
\end{equation*}
\end{proof}

Retaining both factors resolves this ambiguity for linear interpolants. How accurately do they represent the true path?

\begin{lemma}[Continuous interaction approximation]\label{lem:average}
On $I_n=[t_n,t_{n+1}]$, let $\langle vg\rangle_n=h^{-1}\int_{I_n}v(t)g(t)\,\mathrm dt$. Write $I_h v$ for the linear interpolant of exact samples and $e_v=\|v-I_hv\|_{I_n}$, and similarly for $g$. Then
\begin{equation}\label{eq:interaction-bound}
    \|\langle vg\rangle_n-\mathcal J_n(v,g)\| \le \|g\|_{I_n}e_v+\|v\|_{I_n}e_g .
\end{equation}
For a time-H\"older field of exponent $0<\alpha\le1$, $e_v\le [v]_{\alpha}h^\alpha$. For twice continuously differentiable fields, the right side of Equation~\eqref{eq:interaction-bound} can be replaced by
$\frac{h^2}{12}\big(\|g\|_{I_n}\|v''\|_{I_n}+\|v\|_{I_n}\|g''\|_{I_n}\big)$.
\end{lemma}
\begin{proof}
Subtract the product of the interpolants one factor at a time,
\begin{equation*}
    \langle vg\rangle_n-\mathcal J_n(v,g) =\frac{1}{h}\int_{I_n}\big[(v-I_hv)g+(I_hv)(g-I_hg)\big]\,\mathrm dt.
\end{equation*}
Since $\|I_hv\|_{I_n}\le\|v\|_{I_n}$, taking norms gives Equation~\eqref{eq:interaction-bound}. At $t=t_n+sh$, the two endpoint differences give
\begin{equation*}
    \|v(t)-(I_hv)(t)\|\le [v]_\alpha h^\alpha \big[(1-s)s^\alpha+s(1-s)^\alpha\big]\le [v]_\alpha h^\alpha .
\end{equation*}
For $w=v,g$ of class $C^2$, the two-node Lagrange interpolation remainder \cite{nistInterpolation} gives the pointwise bound
$\frac{h^2}{2}s(1-s)\|w''\|_{I_n}$. Integrating this bound in the product difference gives the coefficient $\frac{1}{2}\int_0^1s(1-s)\,\mathrm ds=\frac{1}{12}$.
\end{proof}

For affine factors the interpolation error vanishes, even when both factors change rapidly. For rough paths the correction in Lemma~\ref{lem:forget} alone implies no improvement in the order of approximation to the true average.

\paragraph{How much is left for memory to learn?}
Let $U$ solve Equation~\eqref{eq:formal} at $\varepsilon=1$ on the working grid. We take the responses and targets on the same grid. The discrete solution may differ from the reference data $\mathbf u$. Write
\begin{equation*}
    \operatorname{Res}_h(Y)=Y-Z-\mathcal H_h\mathcal N(Y),\quad K=\max_{0\le j<M}\|S^jP\|.
\end{equation*}
The defect $\operatorname{Res}_h(B)$ is computable without $U$. To relate it to the error, assume that at each time $\mathcal N$ is $C^3$ on a convex set containing the fields compared below, with derivative bounds $L_1,L_2,L_3$, respectively.

\begin{lemma}[Truncated physical response error]\label{lem:trunc}
Set $F_3=D+E$, $Y=B-Z=A+C+F_3$, and $H=\|\mathcal H_h\|\le KT$. Then
\begin{align}
    &\|U-B\|\le e^{KL_1T}\|\operatorname{Res}_h(B)\|,\label{eq:defect-stability}\\ &\|\operatorname{Res}_h(B)\|\le H\left( L_1\|F_3\|+\frac{L_2}{2}\|C+F_3\|(\|Y\|+\|A\|) +\frac{L_3}{6}\|Y\|^3\right).\label{eq:trunc-est}
\end{align}
\end{lemma}
\begin{proof}
First consider any candidate $V$ in the stated set. Subtracting its defect equation from $\operatorname{Res}_h(U)=0$ and using Equation~\eqref{eq:history} gives
\begin{equation*}
    U_n-V_n=-\operatorname{Res}_h(V)_n+ h\sum_{j<n} S^{n-1-j}P\big[\mathcal N(U_j)-\mathcal N(V_j)\big].
\end{equation*}
Let $e_n=\|U_n-V_n\|$ and $\lambda=hKL_1$. The derivative bound yields
\begin{equation*}
    e_n\le a_n:=\|\operatorname{Res}_h(V)\|+\lambda\sum_{j<n}e_j,\quad a_{n+1}=a_n+\lambda e_n\le(1+\lambda)a_n .
\end{equation*}
This discrete Gr\"onwall argument \cite{emmrich1999discrete} gives $e_n\le(1+\lambda)^n a_0\le e^{KL_1t_n}\|\operatorname{Res}_h(V)\|$. Taking the maximum gives
\begin{equation}\label{eq:candidate-defect}
    \|U-V\|\le e^{KL_1T}\|\operatorname{Res}_h(V)\|.
\end{equation}
Setting $V=B$ proves Equation~\eqref{eq:defect-stability}. To estimate its defect, compare the four responses in Equation~\eqref{eq:responses} with Taylor's formula at $Z$,
\begin{equation*}
    \begin{aligned} &Y=\mathcal H_h\big(\mathcal N(Z)+\mathcal N'(Z)(A+C)+\frac{1}{2}\mathcal N''(Z)[A,A]\big),\\ &\mathcal N(B)=\mathcal N(Z)+\mathcal N'(Z)Y+\frac{1}{2}\mathcal N''(Z)[Y,Y]+R_3, \quad \|R_3\|\le \frac{L_3}{6}\|Y\|^3 . \end{aligned}
\end{equation*}
Since $Y-A-C=F_3$ and the second derivative is symmetric, subtraction gives
\begin{equation*}
    \operatorname{Res}_h(B)=Y-\mathcal H_h\mathcal N(B) =-\mathcal H_h\big(\mathcal N'(Z)F_3+\frac{1}{2}\mathcal N''(Z)[Y-A,Y+A]+R_3\big).
\end{equation*}
Now $Y-A=C+F_3$ and $\|Y+A\|\le\|Y\|+\|A\|$. Applying the derivative bounds proves Equation~\eqref{eq:trunc-est}.
\end{proof}

With bounded derivatives and $\|\mathcal N(Z)\|$, the successive responses are $O(H),O(H^2),O(H^3)$ as $H\to0$, so the defect is $O(H^4)$. At fixed $T$, even $S=P=I$ gives $H=T$ for every $h$. Refining the time grid alone need not remove the truncation error.

Let $\mathcal R_\theta(\mathbf X,\mathbf u_0)$ denote the full correction in Equation~\eqref{eq:prediction}. Given continuous factor paths through the samples, replace channels five and six by their exact product averages to form $\mathbf X^*$. Lemma~\ref{lem:average} bounds $\eta=\|\mathbf X-\mathbf X^*\|$ by summing the physical pair errors and taking the maximum over both channels and all segments.

We separate the cost of interpolating the factors from the defect that remains even with exact averages.

\begin{theorem}[Error bound of PSMO]\label{thm:error}
Let $R^*=\mathcal R_\theta(\mathbf X^*,\mathbf u_0)$ and assume that the correction is Lipschitz in its first argument with constant $L_X$ on the comparison set. Then
\begin{equation}\label{eq:psmo-error}
    \|\widehat{\mathbf u}-\mathbf u\| \le \|U-\mathbf u\|+L_X\eta+ e^{KL_1T}\big\|\operatorname{Res}_h(B)+R^* -\mathcal H_h[\mathcal N(B+R^*)-\mathcal N(B)]\big\|.
\end{equation}
Here corrections are extended by zero at time zero, and the derivative bounds include $B+R^*$.
\end{theorem}
\begin{proof}
Let $R_\theta=\mathcal R_\theta(\mathbf X,\mathbf u_0)$ and $V^*=B+R^*$. Inserting $V^*$ and $U$ separates the three sources of error,
\begin{equation*}
    \begin{aligned} &\widehat{\mathbf u}-\mathbf u=(R_\theta-R^*)+(V^*-U)+(U-\mathbf u),\\ &7\|\widehat{\mathbf u}-\mathbf u\|\le L_X\eta+e^{KL_1T}\|\operatorname{Res}_h(V^*)\|+\|U-\mathbf u\|. \end{aligned}
\end{equation*}
The inequality uses Lipschitz continuity for the first term and Equation~\eqref{eq:candidate-defect} for the second. To express the remaining defect in terms of the baseline, add and subtract $\mathcal H_h\mathcal N(B)$,
\begin{equation*}
    \operatorname{Res}_h(V^*)=B+R^*-Z-\mathcal H_h\mathcal N(B+R^*) =\operatorname{Res}_h(B)+R^*-\mathcal H_h[\mathcal N(B+R^*)-\mathcal N(B)] .
\end{equation*}
Substitution proves Equation~\eqref{eq:psmo-error}.
\end{proof}

The last term in Equation~\eqref{eq:psmo-error} measures how much of the baseline defect survives correction. To evaluate the defect on the actual prediction, use $R_\theta$ in place of $R^*$ and omit $L_X\eta$.

\subsection{Does Memory Amplify Errors? Stability Analysis}

We compare two inputs to the same trained model. All statistics and weights are fixed. To separate the effect of the driving path from the chosen stochastic integrator, measure input changes by
\begin{equation*}
    d_{\rm in}=\max\{\|\delta\mathbf u_0\|,\|\delta\mathbf W\|,\|\delta Z\|\},
\end{equation*}
where $\delta$ denotes the difference between runs. The linear response is known from the inputs. For fixed deterministic forcing, iterating Equation~\eqref{eq:propagation} and summing the increments gives
\begin{equation*}
    \delta Z_n=S^n\delta\mathbf u_0+ \sigma\sum_{j=0}^{n-1}S^{n-1-j}P\,\delta\Delta\mathbf W_j,\quad \delta\mathbf W_n=\sum_{j=0}^{n-1}\delta\Delta\mathbf W_j .
\end{equation*}
Taking norms and maximizing over time yields
\begin{equation}\label{eq:raw-stability}
    d_{\rm in}\le\max\left\{K_0\|\delta\mathbf u_0\|+ |\sigma| K\sum_{j<M}\|\delta\Delta\mathbf W_j\|,\quad \sum_{j<M}\|\delta\Delta\mathbf W_j\|\right\}, \quad K_0=\max_{0\le j\le M}\|S^j\|.
\end{equation}
For oscillatory paths, the sum in Equation~\eqref{eq:raw-stability} can be large even when the path difference stays small. We therefore retain $d_{\rm in}$ and first ask how a perturbation of this size changes the baseline and the twelve channels supplied to memory.

\begin{lemma}[Segment encoding stability]\label{lem:encoding}
Suppose the derivative bounds of Lemma~\ref{lem:trunc} hold and the factor maps $Z\mapsto(v_a,g_a)$ are Lipschitz with constant $L_f$. Assume $A,C,v_a,g_a,G,\mathbf W$ have norms bounded by $R$ in both runs. Define
\begin{equation*}
    \begin{alignedat}{2} c_A&=HL_1, &\quad c_C&=H(L_1c_A+L_2R),\\ c_D&=H(L_2Rc_A+\frac{L_3R^2}{2}), &\quad c_E&=H(L_1c_C+L_2R). \end{alignedat}
\end{equation*}
Then $\|\delta B\|\le c_B d_{\rm in}$ and $\|\delta\mathbf X\|\le c_Xd_{\rm in}$, where
\begin{equation*}
    c_B=1+c_A+c_C+c_D+c_E,\quad c_X=\max\{2c_B,\sqrt m L_f,2mRL_f,R(1+\sqrt m L_f)\}.
\end{equation*}
\end{lemma}
\begin{proof}
Use primes for the second run and set $N_j=\mathcal N^{(j)}(Z)$, $\bar N_j=\mathcal N^{(j)}(Z')$. The mean value bound gives $\|N_j-\bar N_j\|\le L_{j+1}\|\delta Z\|$ for $j=0,1,2$. In Equation~\eqref{eq:responses}, vary the base point and each argument separately,
\begin{equation*}
    \begin{aligned} N_1 V-\bar N_1 V'&=N_1\delta V+(N_1-\bar N_1)V',\quad V=A,C,\\ N_2[A,A]-\bar N_2[A',A']&=N_2[\delta A,A]+N_2[A',\delta A]+(N_2-\bar N_2)[A',A'] . \end{aligned}
\end{equation*}
Applying $\mathcal H_h$ and using the bounds on $A,C$ yields
\begin{equation*}
    \begin{alignedat}{2} \|\delta A\|&\le HL_1\|\delta Z\|, &\quad \|\delta C\|&\le H(L_1\|\delta A\|+L_2R\|\delta Z\|),\\ \|\delta D\|&\le H(L_2R\|\delta A\|+\frac{1}{2} L_3R^2\|\delta Z\|), &\quad \|\delta E\|&\le H(L_1\|\delta C\|+L_2R\|\delta Z\|). \end{alignedat}
\end{equation*}
Successive substitution gives the four constants, and adding the errors gives $c_Bd_{\rm in}$.

For interpolants $v_s,g_s$, the difference of products is $(v_s-v_s')g_s+v_s'(g_s-g_s')$. Convexity bounds each interpolated difference by the maximum endpoint difference. Integrating gives
\begin{equation}\label{eq:pair-lip}
    \|\delta\mathcal J(v,g)\|\le R(\|\delta v\|+\|\delta g\|).
\end{equation}
Since $\|\delta G\|\le \frac{1}{\sqrt m}\sum_a\|\delta g_a\|\le\sqrt m L_f d_{\rm in}$, Equation~\eqref{eq:pairs} yields
\begin{equation*}
    \|\delta\mathcal P\|\le2mRL_fd_{\rm in},\quad \|\delta\mathcal J(G,\mathbf W)\|\le R(1+\sqrt m L_f)d_{\rm in}.
\end{equation*}
Each increment costs at most $2\|\delta V\|$ for $V=\mathbf W,Z,A,C,D+E$. The maximum over Equation~\eqref{eq:channels} gives $c_Xd_{\rm in}$.
\end{proof}

\paragraph{The cost of a long history.}
A prediction can depend on every previous segment. When their errors reinforce one another, the sum of the lag weights in absolute value controls the amplification.

Let $\mathcal T_\ell=\mathcal F^{-1}\operatorname{diag}(\kappa_k(\ell))\mathcal F$ act on spatial fields. Define
\begin{equation*}
    \Lambda=\sum_{\ell=0}^{M-1}\|\mathbf L_\ell\|,\quad I_* =\max_n\|\mathbf I_n\|,\quad \Gamma=\sum_{\ell=0}^{M-1}\|\mathcal T_\ell\|,\quad D_* =\sum_{\ell=-2}^2|d_\ell|.
\end{equation*}
In the maximum norm the spatial convolution norm is bounded by the absolute sum of its impulse response. Using the largest Fourier multiplier alone would give an estimate in the spatial Euclidean norm.

\begin{lemma}[Memory readout stability]\label{lem:read}
Let $a_X,a_0$ be the largest inverse scales for the segment and initial field, respectively. Write $p_i$ for the norm of the linear part of $P_i$, and $L_{\rm MLP}$ for a Lipschitz constant of the MLP. Assume $\|\widetilde{\mathbf X}^{(7)}\|\le R_7$ and $\|\mathcal D\mathbf q\|\le R_q$ on the comparison set. Put
\begin{equation*}
    J_q=(1+p_op_s\|\mathcal D\|R_7)p_q(1+L_{\rm MLP}).
\end{equation*}
Then $\|\delta\mathcal R_\theta\|\le L_X\|\delta\mathbf X\|+L_0\|\delta\mathbf u_0\|$, with
\begin{align*}
    &L_X=s_{\rm res} a_X\left[\Gamma p_{\rm spec}+p_{\rm loc}+D_* +\gamma(r)\big(J_q\Lambda p_h+p_op_s R_q\big)\right],\\ &L_0=s_{\rm res} a_0 \gamma(r)J_q I_*p_0 .
\end{align*}
\end{lemma}
\begin{proof}
Fixed normalization gives $\|\delta\widetilde{\mathbf X}\|\le x:=a_X\|\delta\mathbf X\|$ and $\|\delta\widetilde{\mathbf u}_0\|\le z:=a_0\|\delta\mathbf u_0\|$. From Equation~\eqref{eq:lags} and the residual connection in Equation~\eqref{eq:readout},
\begin{equation*}
    \begin{aligned} &\|\delta\mathbf m_n\|\le\sum_{j=1}^n\|\mathbf L_{n-j}\| p_hx+\|\mathbf I_n\| p_0z \le\Lambda p_hx+I_*p_0z,\\ &\|\delta\mathbf q\|\le p_q(1+L_{\rm MLP})\|\delta\mathbf m\|. \end{aligned}
\end{equation*}
Write $w=\widetilde{\mathbf X}^{(7)}$. The product difference is
$(\mathcal D\,\delta\mathbf q)\odot w+(\mathcal D\mathbf q')\odot\delta w$, with primes denoting the second run. Thus
\begin{equation*}
    \|\delta R^{\rm mem}\|\le(1+p_op_s\|\mathcal D\|R_7)\|\delta\mathbf q\|+p_op_sR_qx \le(J_q\Lambda p_h+p_op_sR_q)x+J_q I_*p_0z .
\end{equation*}
Inverting the spatial transform in Equation~\eqref{eq:spectral} and using zero padding in Equation~\eqref{eq:local} gives
\begin{equation*}
    \|\delta R_n^{\rm spec}\|\le\sum_{j=1}^n\|\mathcal T_{n-j}\|p_{\rm spec}x\le\Gamma p_{\rm spec}x,\quad \|\delta R_n^{\rm loc}\|\le(p_{\rm loc}+D_*)x.
\end{equation*}
The fixed mean cancels in Equation~\eqref{eq:prediction}. Inserting the three bounds into
\begin{equation*}
    \|\delta\mathcal R_\theta\|\le s_{\rm res}\big(\|\delta R^{\rm spec}\|+\|\delta R^{\rm loc}\| +\gamma(r)\|\delta R^{\rm mem}\|\big)
\end{equation*}
and collecting the coefficients of $\|\delta\mathbf X\|$ and $\|\delta\mathbf u_0\|$ gives $L_X$ and $L_0$.
\end{proof}

Lemma~\ref{lem:read} provides $L_X$ in Theorem~\ref{thm:error}. For changes in the original inputs, we must also include the baseline and the direct contribution of the initial field.

\begin{theorem}[Stability of PSMO]\label{thm:stab}
Under Lemmas~\ref{lem:encoding} and~\ref{lem:read},
\begin{equation*}
    \|\delta\widehat{\mathbf u}\|\le (c_B+L_Xc_X+L_0)d_{\rm in}.
\end{equation*}
\end{theorem}
\begin{proof}
Subtract the predictions and apply Lemma~\ref{lem:read} to the correction. Lemma~\ref{lem:encoding} then controls both the baseline and the segment sequence,
\begin{equation*}
    \begin{aligned} \|\delta\widehat{\mathbf u}\| &\le\|\delta B\|+L_X\|\delta\mathbf X\|+L_0\|\delta\mathbf u_0\|\\ &\le(c_B+L_Xc_X)d_{\rm in}+L_0\|\delta\mathbf u_0\| \le(c_B+L_Xc_X+L_0)d_{\rm in}. \end{aligned}
\end{equation*}
Here $L_0$ accounts for the direct projection of the initial field in Equation~\eqref{eq:lags}.
\end{proof}

Halving $h$ doubles the number of lags. How should their weights scale to keep the bound in Theorem~\ref{thm:stab} uniform?

\begin{corollary}[Resolution-uniform stability]\label{cor:uniform}
If $c_B,c_X,L_X,L_0$ stay bounded along a family of grids, the same Lipschitz bound holds with one constant for the entire family. A sufficient condition is uniform boundedness of the other factors in these constants together with
\begin{equation*}
    \|\mathbf L_\ell\|+\|\mathcal T_\ell\| \le C\big(h+\mathbf 1_{\{\ell=0\}}\big).
\end{equation*}
\end{corollary}
\begin{proof}
Since $Mh=T$ and each circular shift in Appendix~\ref{app:architecture} has norm one,
\begin{equation*}
    \Lambda+\Gamma\le C\sum_{\ell=0}^{M-1}(h+\mathbf 1_{\{\ell=0\}})=C(T+1),\quad \|\mathcal D\|\le \frac{1}{\sqrt d}\sum_{i=1}^d(1+1)=2\sqrt d .
\end{equation*}
With the remaining factors uniformly bounded, $c_B+L_Xc_X+L_0$ has a finite supremum over the grids. Use this supremum in Theorem~\ref{thm:stab}.
\end{proof}

The distinction between fixed and increasing resolution matters here. A constant temporal basis of unit Euclidean norm has absolute sum $\sqrt M$. Likewise, the first coordinate of the initial lag table in Appendix~\ref{app:architecture} is at least $0.18e^{-1}$ at every lag. Thus neither basis normalization nor the stated initialization guarantees the required bounds. Spatial derivatives in the physical factors can also grow with resolution.

\subsection{From Discrete Segments to Continuous Fields: Convergence Analysis}

As segments shrink, increments vanish and averaged interactions approach instantaneous products. What must the readout learn from the remaining features?

Let $\rho=(h,\Delta x)\to0$, where $\Delta x$ is the spatial mesh size. Write $\Pi_\rho$ for space--time sampling and use a subscript $\rho$ for computed quantities. Assume continuous fields on a compact space--time domain, and take $Z$ from Equation~\eqref{eq:linear}. To define the continuum responses in Equation~\eqref{eq:responses}, replace $\mathcal H_h$ by the integral operator $\mathcal H$ in Equation~\eqref{eq:source}. We require well-defined products and directional derivatives in these formulas. These hypotheses can be imposed at a fixed spatial regularization. Removing a cutoff in a singular SPDE requires separate estimates and is outside the scope of this argument.

Since $E$ depends on $C$ and $C$ on $A$, we first trace how each response inherits earlier errors.

\begin{lemma}[Physical response consistency]\label{lem:phys-cons}
For $i=A,C,D,E$, let $F_i$ map the preceding fields to response $i$ by Equation~\eqref{eq:responses}, including propagation. Its arguments $y_i$ are respectively $Z,(Z,A),(Z,A),(Z,C)$. Suppose the discrete maps $F_{i,\rho}$ are uniformly Lipschitz with constant $L$ between the sampled and computed arguments. Define
\begin{equation*}
    \epsilon_\rho=\max\left\{\|Z_\rho-\Pi_\rho Z\|, \max_i\|F_{i,\rho}(\Pi_\rho y_i)-\Pi_\rho F_i(y_i)\|\right\}.
\end{equation*}
If $\epsilon_\rho\to0$, then
\begin{equation*}
    \max_{V\in\{Z,A,C,D,E,B\}}\|V_\rho-\Pi_\rho V\| \le 5(1+L)^3\epsilon_\rho .
\end{equation*}
\end{lemma}
\begin{proof}
Write $e_V=\|V_\rho-\Pi_\rho V\|$ and let $y_{i,\rho}$ collect the computed arguments. Inserting the response at exact samples yields
\begin{equation*}
    \begin{aligned} e_i&\le \|F_{i,\rho}(y_{i,\rho})-F_{i,\rho}(\Pi_\rho y_i)\| +\|F_{i,\rho}(\Pi_\rho y_i)-\Pi_\rho F_i(y_i)\|\\ &\le L\|y_{i,\rho}-\Pi_\rho y_i\|+\epsilon_\rho . \end{aligned}
\end{equation*}
Starting from $e_Z\le\epsilon_\rho$ and using the arguments of each response gives
\begin{equation*}
    e_A\le(1+L)\epsilon_\rho,\quad \max\{e_C,e_D\}\le L\max\{e_Z,e_A\}+\epsilon_\rho\le(1+L)^2\epsilon_\rho .
\end{equation*}
Hence $e_E\le L\max\{e_Z,e_C\}+\epsilon_\rho\le(1+L)^3\epsilon_\rho$. Summing the five field errors in Equation~\eqref{eq:baseline} gives the stated bound.
\end{proof}

The consistency tests in this lemma use only prescribed continuum inputs. For example, if a source $b$ evaluated on those inputs has discrete error $e_b$, the corresponding test error is at most
$\|\mathcal H_h\|e_b+\|\mathcal H_h\Pi_\rho b-\Pi_\rho\mathcal H b\|$.
The segment channels require separate control of the factors.

\begin{lemma}[Segment representation consistency]\label{lem:seg-cons}
Let $\xi_\rho$ be the largest sampling error among $\mathbf W_\rho$ and the computed factors $v_{a,\rho},g_{a,\rho}$ relative to $W,v_a,g_a$. Let $\omega(h)$ be the largest temporal modulus of continuity over distances at most $h$ for these continuum fields and $Z,A,C,D,E$. With uniformly bounded fields and fixed $m$, define
\begin{equation*}
    X(t)=\big(0,Z,A,C,-\textstyle\sum_a v_ag_a,GW,G,B,0,0,0,0\big)(t).
\end{equation*}
Under Lemma~\ref{lem:phys-cons}, there is a grid-independent $C_*$ such that, sampling at right endpoints,
\begin{equation}\label{eq:seg-cons}
    \|\mathbf X_\rho-\Pi_\rho X\| \le C_*\big(\epsilon_\rho+\xi_\rho+\omega(h)\big).
\end{equation}
\end{lemma}
\begin{proof}
Let $V_n^*=(\Pi_\rho V)_n$ and $e_V=\|V_\rho-\Pi_\rho V\|$. Lemma~\ref{lem:phys-cons} controls the endpoint fields, and $e_G\le \frac{1}{\sqrt m}\sum_a e_{g_a}\le\sqrt m\,\xi_\rho$. For $V\in\{W,Z,A,C,D,E\}$, the triangle inequality yields
\begin{equation*}
    \|\Delta V_{\rho,n}\|\le \|V_{\rho,n+1}-V_{n+1}^*\|+\|V_{n+1}^*-V_n^*\|+\|V_n^*-V_{\rho,n}\| \le2e_V+\omega(h).
\end{equation*}
Adding the bounds for $D$ and $E$ covers the last channel.

For each interaction, compare the segment with the constant pair $(v_{n+1}^*,g_{n+1}^*)$. Both computed endpoints of $v$ lie within $e_v+\omega_v(h)$ of $v_{n+1}^*$, where $\omega_v$ is its temporal modulus. With a common field bound $R$, Equation~\eqref{eq:pair-lip} gives
\begin{equation*}
    \|\mathcal J_n(v_\rho,g_\rho)-v_{n+1}^*g_{n+1}^*\| \le R\big[e_v+e_g+\omega_v(h)+\omega_g(h)\big].
\end{equation*}
Summing over $m$ pairs gives $2mR(\xi_\rho+\omega(h))$ for the physical interaction. Since $\omega_G(h)\le\sqrt m\,\omega(h)$, the driving interaction contributes at most $R(1+\sqrt m)(\xi_\rho+\omega(h))$. Taking the maximum proves Equation~\eqref{eq:seg-cons}.
\end{proof}

Equation~\eqref{eq:seg-cons} describes the raw channels. Although their increments vanish, a readout whose sensitivity grows as the grid is refined could still assign those increments a finite contribution.

\paragraph{What must be learned?}
Let $z=(X,u_0)$ denote the limiting features. Suppose that on the input class the residual $u-B=\mathcal C(z)$ is a continuous function of these features. This requires any two inputs with identical limiting features to have identical residuals. We test the learned corrections on a dense subset $\mathcal A$ of the feature class by requiring
\begin{equation}\label{eq:calibration}
    b_\rho(y):=\|\mathcal R_{\theta_\rho}(\Pi_\rho y)-\Pi_\rho\mathcal C(y)\|\longrightarrow0 \quad (y\in\mathcal A).
\end{equation}
Here sampling acts componentwise, and the readout uses its own stored statistics at each resolution. This is a learning assumption. A finite training loss on one grid does not establish it.

Uniform stability lets us transfer the estimate from a nearby test input to a new input and then to its computed segments.

\begin{theorem}[Convergence of PSMO]\label{thm:conv}
Assume Lemmas~\ref{lem:phys-cons} and~\ref{lem:seg-cons}, $\xi_\rho\to0$, and $e_{0,\rho}=\|\mathbf u_{0,\rho}-\Pi_\rho u_0\|\to0$. Suppose Equation~\eqref{eq:calibration} holds and the corrections have a common Lipschitz constant $L_R$ on computed and sampled features, as provided by a uniform bound on $L_X+L_0$. Then for each input
\begin{equation}\label{eq:conv-rate}
    \|\widehat{\mathbf u}_\rho-\Pi_\rho u\| \le C\big(\epsilon_\rho+\xi_\rho+\omega(h)+e_{0,\rho}\big)+b_\rho(z) \longrightarrow0 .
\end{equation}
If $Q_\rho$ reconstructs fields by multilinear interpolation on rectangular grids, including the supplied initial value, then $Q_\rho\widehat{\mathbf u}_\rho\to u$ uniformly.
\end{theorem}
\begin{proof}
Fix $z$ and choose $y\in\mathcal A$ independently of the grid. Write $\mathcal R_\rho=\mathcal R_{\theta_\rho}$. Inserting the prediction and target at $y$ and using nonexpansive sampling gives
\begin{equation*}
    \begin{aligned} b_\rho(z)&\le\|\mathcal R_\rho(\Pi_\rho z)-\mathcal R_\rho(\Pi_\rho y)\| +b_\rho(y)+\|\Pi_\rho\mathcal C(y)-\Pi_\rho\mathcal C(z)\|\\ &\le L_R\|z-y\|+b_\rho(y)+\|\mathcal C(y)-\mathcal C(z)\| . \end{aligned}
\end{equation*}
First take the upper limit as $\rho\to0$. Equation~\eqref{eq:calibration} removes $b_\rho(y)$. Then let $y\to z$ within $\mathcal A$. Continuity of $\mathcal C$ gives $b_\rho(z)\to0$.

With $z_\rho=(\mathbf X_\rho,\mathbf u_{0,\rho})$, insert the correction evaluated at exact samples and use $u=B+\mathcal C(z)$,
\begin{equation*}
    \begin{aligned} \|\widehat{\mathbf u}_\rho-\Pi_\rho u\| &\le \|B_\rho-\Pi_\rho B\|+\|\mathcal R_\rho(z_\rho)-\mathcal R_\rho(\Pi_\rho z)\|+b_\rho(z)\\ &\le 5(1+L)^3\epsilon_\rho+ L_R\max\{C_*(\epsilon_\rho+\xi_\rho+\omega(h)),e_{0,\rho}\}+b_\rho(z). \end{aligned}
\end{equation*}
The second line uses Lemmas~\ref{lem:phys-cons} and~\ref{lem:seg-cons} and proves Equation~\eqref{eq:conv-rate}. Finally, multilinear interpolation averages neighboring nodal values with nonnegative weights summing to one. For maximum cell diameter $d_\rho$ and space--time modulus $\omega_u$,
\begin{equation*}
    \|Q_\rho\widehat{\mathbf u}_\rho-u\| \le\max\{e_{0,\rho},\|\widehat{\mathbf u}_\rho-\Pi_\rho u\|\}+\omega_u(d_\rho)\to0 .\qedhere
\end{equation*}
\end{proof}

Even with almost sure convergence, rare large errors may dominate the mean square. A moment bound controls their contribution.

\begin{corollary}[Mean-square convergence]\label{cor:ms}
Suppose the hypotheses of Theorem~\ref{thm:conv} hold almost surely along a refining sequence on a common probability space. If the measurable errors $E_\rho=\|Q_\rho\widehat{\mathbf u}_\rho-u\|$ satisfy $\sup_\rho\mathbb{E}[E_\rho^{2+\delta}]<\infty$ for some $\delta>0$, then $\mathbb{E}[E_\rho^2]\to0$.
\end{corollary}
\begin{proof}
By Theorem~\ref{thm:conv}, $E_\rho\to0$ almost surely. The moment bound ensures uniform integrability of $E_\rho^2$, so the uniform integrability criterion for $L^1$ convergence \cite{durrett2019probability} applies to the squared errors. To see this directly, split at a fixed $K'>0$ and use $1\le\big(\frac{E_\rho}{K'}\big)^\delta$ on $\{E_\rho>K'\}$,
\begin{equation*}
    \mathbb{E}[E_\rho^2]\le \mathbb{E}[E_\rho^2\mathbf 1_{\{E_\rho\le K'\}}] +(K')^{-\delta}\sup_\rho\mathbb{E}[E_\rho^{2+\delta}].
\end{equation*}
The first integrand is bounded by $(K')^2$, so its expectation vanishes by dominated convergence. Taking the upper limit in $\rho$ and then letting $K'\to\infty$ proves the claim.
\end{proof}

This also gives mean-square convergence at each fixed time and spatial location.

\section{Numerical Experiments} \label{sec:exp}
In this section, we evaluate PSMO along three complementary dimensions: predictive accuracy across SPDEs with different stochastic dynamics and spatial dimensions, the contributions of individual architectural components to predictive performance, and computational efficiency relative to existing neural operators.

\subsection{Setting the Stage}

\paragraph{Baselines, benchmark and implementation details.}
We compare PSMO with six representative neural operators: DeepONet \cite{lu2021learning}, FNO \cite{li2021fourier}, Galerkin Transformer (GT) \cite{cao2021choose}, NSPDE \cite{salvi2022neural}, NORS \cite{hu2022neural}, and DLR-Net \cite{gong2023deep}. We adopt seven benchmark configurations from SPDEBench \cite{2026spdebench}, covering five representative SPDEs: the stochastic Korteweg--de Vries (KdV) equation under two noise settings, the stochastic $\Phi^4_1$ equation with two noise intensities, the Kardar--Parisi--Zhang (KPZ) equation, the two-dimensional stochastic Navier--Stokes (NS) equations, and the stochastic $\Phi^4_3$ equation. These benchmarks span different spatial dimensions, nonlinear dynamics, and stochastic forcing mechanisms. For each method, we train the models for 1,000 epochs and select the checkpoint with the lowest validation error for evaluation on the test set. All experiments are conducted on a workstation equipped with a single NVIDIA GeForce RTX 4090 GPU (24GB). The detailed SPDE benchmark configurations are provided in Section~\ref{subsubsec:SPDE}. Appendix~\ref{app:exp_config} provides further experimental details.

\paragraph{Evaluation metrics.}
We measure predictive accuracy using the relative $L^2$ error, computed over the entire spatiotemporal trajectory and averaged across all test samples:
\begin{equation}
    \label{eq:rel-l2}\mathrm{Rel.} L^2 = \frac{1}{N_{\mathrm{test}}} \sum_{i=1}^{N_{\mathrm{test}}} \frac{\|\widehat{\mathbf u}^{(i)}-\mathbf u^{(i)}\|_{L^2}} {\|\mathbf u^{(i)}\|_{L^2}},
\end{equation}
where $N_{\mathrm{test}}$ is the number of test samples, $\widehat{\mathbf u}^{(i)}$ and $\mathbf u^{(i)}$ denote the predicted and reference trajectories, respectively, and the $L^2$ norm is evaluated over all spatial and predicted temporal grid points.

\subsection{How Well Can We Predict?}

\begin{table}[t]
    \centering
    \caption{Quantitative comparison of PSMO with baseline methods across seven SPDE benchmark configurations. Results
    are reported as mean \textpm{} standard deviation across three random seeds (100, 200, 300). The best results are highlighted in \colorbox{bestgreen}{\textbf{green}}, and second-best results are \underline{underlined}. \colorbox{failred}{$>1$} indicates failure to converge. Improvement denotes the relative error reduction over the second-best method.
    }
    \label{tab:main_results}
    \setlength{\tabcolsep}{5pt}
    \renewcommand{\arraystretch}{1.25}
    \resizebox{\textwidth}{!}{
    \begin{tabular}{lccccccc}
        \toprule
        \multirow{2}{*}{Method}
        & \multicolumn{2}{c}{KdV}
        & \multicolumn{2}{c}{$\Phi^4_1$}
        & KPZ
        & NS
        & $\Phi^4_3$ \\
        \cmidrule(lr){2-3}
        \cmidrule(lr){4-5}
        \cmidrule(lr){6-6}
        \cmidrule(lr){7-7}
        \cmidrule(lr){8-8}
        & Q-Wiener
        & Cylindrical
        & $\sigma=0.1$
        & $\sigma=1$
        & $\sigma=1,\lambda=0.5$
        & Q-Wiener
        & $J=8$ \\
        \midrule

        DeepONet
        & 6.79e-03 \textpm{} 1.65e-04
        & 1.64e-01 \textpm{} 2.46e-03
        & 1.27e-01 \textpm{} 1.04e-03
        & 7.57e-01 \textpm{} 3.04e-03
        & 6.61e-01 \textpm{} 4.59e-03
        & 4.86e-01 \textpm{} 3.78e-03
        & \cellcolor{failred}>1 \\

        FNO
        & 2.69e-03 \textpm{} 1.89e-05
        & 2.95e-02 \textpm{} 7.25e-04
        & 2.34e-02 \textpm{} 2.97e-04
        & 1.50e-01 \textpm{} 2.96e-04
        & 1.34e-01 \textpm{} 3.70e-04
        & 3.22e-02 \textpm{} 3.42e-04
        & 8.11e-01 \textpm{} 4.80e-04 \\

        GT
        & 3.61e-03 \textpm{} 3.35e-04
        & 8.96e-02 \textpm{} 5.80e-04
        & 6.03e-02 \textpm{} 3.85e-03
        & 3.20e-01 \textpm{} 3.62e-03
        & 2.76e-01 \textpm{} 7.77e-03
        & 3.53e-01 \textpm{} 1.53e-03
        & /\footnotemark \\

        NSPDE
        & 6.91e-01 \textpm{} 7.99e-02
        & 2.03e-01 \textpm{} 2.44e-02
        & 5.09e-03 \textpm{} 2.91e-04
        & 1.85e-02 \textpm{} 9.74e-04
        & 4.18e-02 \textpm{} 4.52e-03
        & 1.30e-01 \textpm{} 9.96e-03
        & \cellcolor{failred}>1 \\

        NORS
        & \underline{6.73e-04 \textpm{} 4.74e-05}
        & \underline{2.41e-02 \textpm{} 1.20e-03}
        & 1.34e-02 \textpm{} 8.88e-06
        & 6.55e-02 \textpm{} 2.47e-02
        & \underline{1.36e-02 \textpm{} 2.06e-04}
        & \underline{1.64e-02 \textpm{} 1.07e-05}
        & 1.70e-02 \textpm{} 8.63e-05 \\

        DLR-Net
        & 8.74e-04 \textpm{} 3.10e-05
        & 3.15e-02 \textpm{} 3.34e-03
        & \underline{4.51e-03 \textpm{} 2.78e-04}
        & \underline{1.64e-02 \textpm{} 5.81e-04}
        & 2.34e-02 \textpm{} 2.01e-03
        & 1.65e-02 \textpm{} 5.82e-05
        & \underline{1.69e-02 \textpm{} 4.11e-05} \\

        \midrule

        \textbf{PSMO}
        & \textbf{\cellcolor{bestgreen}1.15e-05 \textpm{} 5.30e-08}
        & \textbf{\cellcolor{bestgreen}2.75e-03 \textpm{} 3.05e-05}
        & \textbf{\cellcolor{bestgreen}5.43e-05 \textpm{} 2.98e-06}
        & \textbf{\cellcolor{bestgreen}2.35e-04 \textpm{} 3.73e-06}
        & \textbf{\cellcolor{bestgreen}7.38e-03 \textpm{} 2.01e-04}
        & \textbf{\cellcolor{bestgreen}1.55e-02 \textpm{} 1.53e-06}
        & \textbf{\cellcolor{bestgreen}6.56e-04 \textpm{} 4.92e-08} \\

        Improvement
        & $\textcolor{Maroon}{\uparrow}$ 98.29\%
        & $\textcolor{Maroon}{\uparrow}$ 88.59\%
        & $\textcolor{Maroon}{\uparrow}$ 98.80\%
        & $\textcolor{Maroon}{\uparrow}$ 98.57\%
        & $\textcolor{Maroon}{\uparrow}$ 45.74\%
        & $\textcolor{Maroon}{\uparrow}$ 5.488\%
        & $\textcolor{Maroon}{\uparrow}$ 96.12\% \\

        \bottomrule
    \end{tabular}
    }
\end{table}
\footnotetext{Training GT on the $\Phi^4_3$ benchmark did not complete within the 48-hour computational budget.}

\subsubsection{Main Results}
\begin{figure}[t]
    \centering
    \includegraphics[width=1\textwidth]{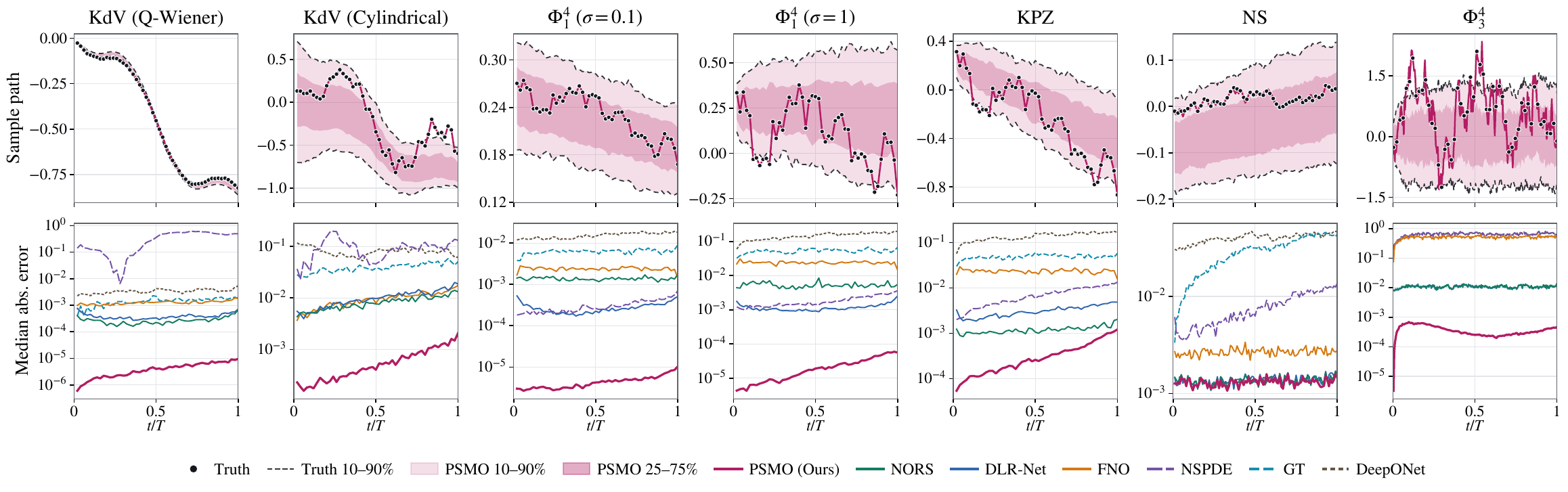}
    \caption{Temporal prediction and error profiles across seven SPDE benchmark configurations. The top row shows representative sample paths of the reference solutions and PSMO predictions, together with the 10--90\% reference quantile bands and the 10--90\% and 25--75\% predicted quantile bands. The bottom row presents the median absolute errors of different methods over normalized time $t/T$ on a logarithmic scale.}
    \label{fig:main_paths}
\end{figure}

As reported in Table~\ref{tab:main_results}, PSMO achieves the lowest relative $L^2$ error among all available results across the seven SPDE benchmark configurations, with error reductions ranging from 5.488\% to 98.80\% over the best-performing baselines. In particular, PSMO reduces prediction errors by more than 98\% for the KdV equation driven by $Q$-Wiener noise and both $\Phi^4_1$ configurations. For the KdV equation driven by cylindrical Wiener noise and the KPZ equation, the corresponding error reductions reach 88.59\% and 45.74\%, respectively. On the three-dimensional $\Phi^4_3$ benchmark, PSMO achieves a relative $L^2$ error of $6.56\times10^{-4}$, outperforming the strongest available baseline by 96.12\%. GT is excluded from this comparison because its training remained incomplete after 48 hours in one seed. Overall, these results demonstrate the consistent predictive advantages of PSMO across diverse stochastic dynamics, noise configurations, and spatial dimensions.

Figure~\ref{fig:main_paths} further examines the temporal predictive behavior of different methods. PSMO closely follows the reference sample paths and captures their stochastic fluctuations, while its predicted quantile bands closely align with those of the reference solutions. The temporal error profiles reveal that PSMO generally maintains lower median absolute errors throughout the prediction horizon, with improvements of several orders of magnitude on selected benchmarks. For the Navier--Stokes equation, PSMO remains competitive with the strongest baselines throughout the temporal domain. These observations complement the quantitative results in Table~\ref{tab:main_results}, indicating that the predictive advantage of PSMO extends beyond aggregate accuracy to the temporal evolution of stochastic fields.

\subsubsection{SPDE Benchmark}\label{subsubsec:SPDE}

\begin{figure}[htbp]
    \centering
    \includegraphics[width=1\textwidth]{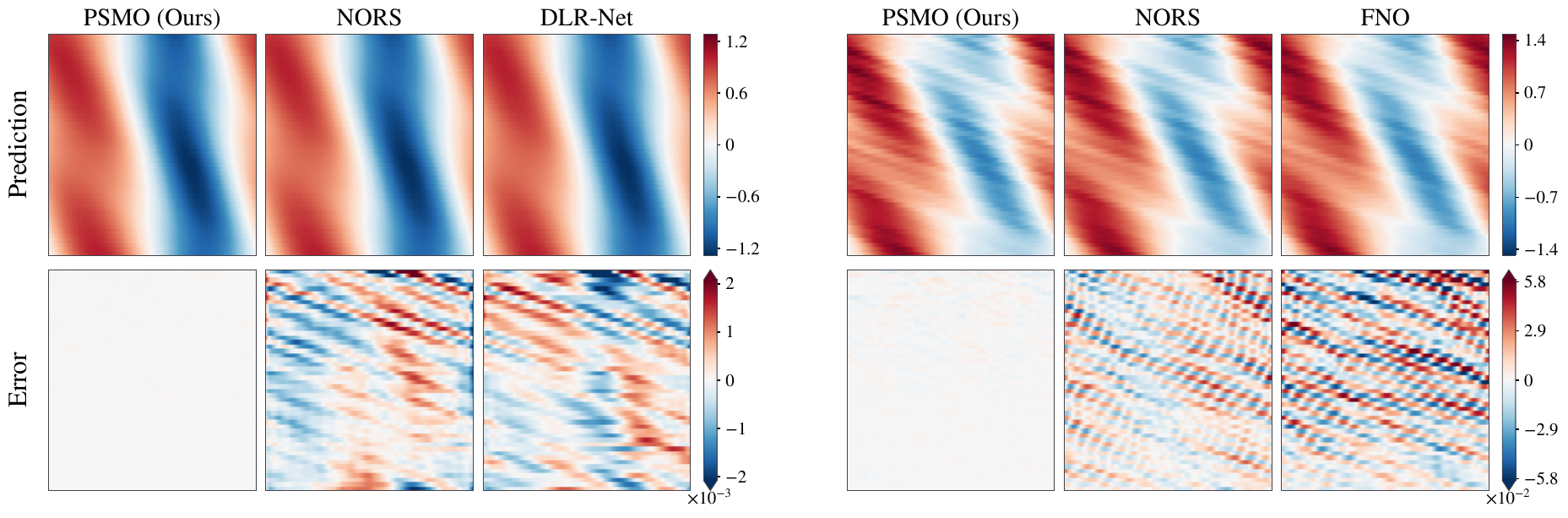}
    \caption{Visualization of predicted spatiotemporal solution fields (top) and corresponding pointwise errors (bottom) for the stochastic KdV equation driven by $Q$-Wiener noise (left) and cylindrical Wiener noise (right).}
    \label{fig:KdV}
\end{figure}

\paragraph{Example 1: stochastic Korteweg--de Vries equation.}
The Korteweg--de Vries (KdV) equation is a classical nonlinear dispersive model originally introduced to describe the propagation of shallow-water waves. Its stochastic extension accounts for random perturbations in wave dynamics, providing a framework for investigating the interplay between nonlinearity, dispersion, and stochastic forcing. We consider the stochastic KdV equation
\begin{equation}
    \begin{cases} \partial_t u+0.1\,\partial_{xxx}u =6u\partial_xu+\sigma\xi, & (t,x)\in(0,0.05]\times[0,1],\\ u(0,x)=u_0(x), & x\in[0,1], \end{cases}
\end{equation}
with periodic boundary conditions, where $u(t,x)$ denotes the wave amplitude, $0.1\,\partial_{xxx}u$ governs dispersive effects, and $\sigma\xi$ represents additive stochastic forcing. We consider two benchmark configurations with a common noise intensity of $\sigma=0.1$: $Q$-Wiener noise with a fixed initial condition and cylindrical Wiener noise with varying initial conditions. In contrast to $Q$-Wiener noise, whose covariance operator attenuates high-frequency modes in this benchmark, cylindrical Wiener noise introduces spatially rougher perturbations. These two configurations allow us to assess the ability of PSMO to capture nonlinear dispersive dynamics under different stochastic forcing and initial conditions. As shown in Figure~\ref{fig:KdV}, PSMO accurately captures the spatiotemporal wave dynamics under both noise configurations while substantially reducing the spatially and temporally structured prediction errors observed in the competing methods.

\begin{figure}[htbp]
    \centering
    \includegraphics[width=1\textwidth]{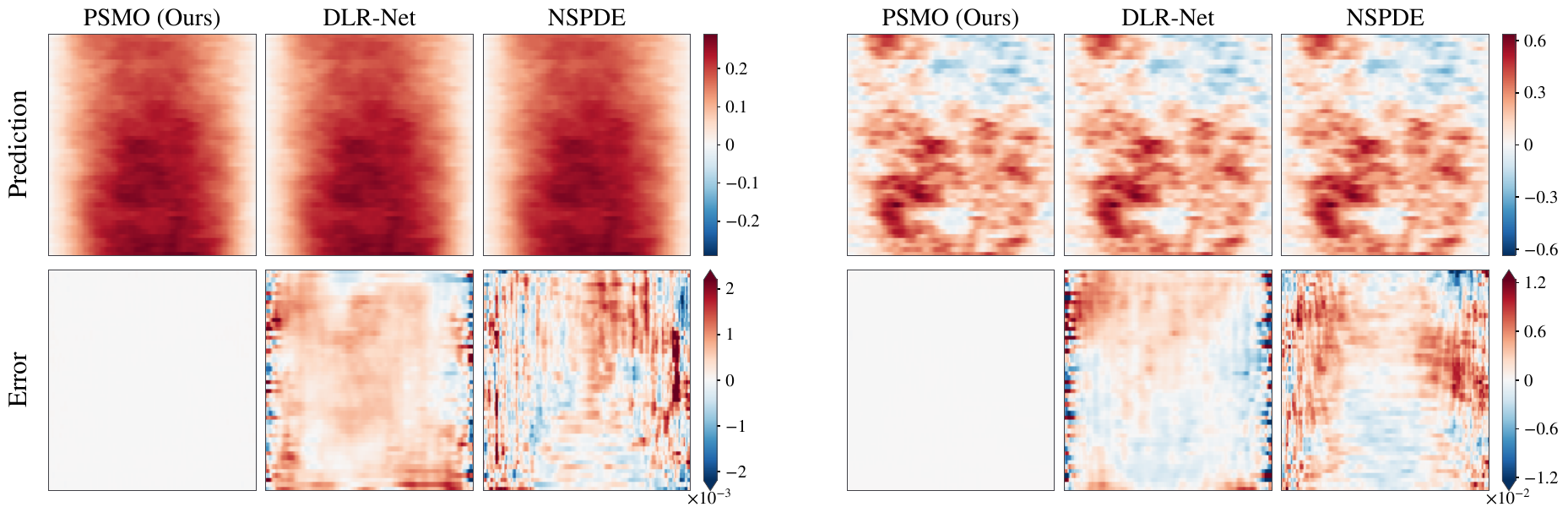}
    \caption{Visualization of predicted spatiotemporal solution fields (top) and corresponding pointwise errors (bottom) for the stochastic $\Phi^4_1$ equation with noise intensities $\sigma=0.1$ (left) and $\sigma=1$ (right).}
    \label{fig:Phi41}
\end{figure}

\paragraph{Example 2: stochastic $\Phi_1^4$ model.}
The dynamical $\Phi^4_1$ model, also known as the stochastic Ginzburg--Landau equation, describes the evolution of a self-interacting scalar field and arises in statistical mechanics and quantum field theory, particularly in the study of phase transitions and critical phenomena. Its governing equation takes the form
\begin{equation}
    \begin{cases} \partial_t u-\partial_{xx}u=3u-u^3+\sigma\xi, & (t,x)\in(0,0.05]\times[0,1],\\ u(0,x)=u_0(x), & x\in[0,1], \end{cases}
\end{equation}
where the diffusion term dissipates spatial fluctuations, the reaction term $3u-u^3$ combines linear growth with cubic damping, and $\sigma\xi$ introduces stochastic fluctuations driven by cylindrical Wiener noise. Unlike its higher-dimensional counterparts, the one-dimensional model is well-defined without renormalization. We consider two noise intensities, $\sigma=0.1$ and $\sigma=1$, to assess the predictive performance of PSMO under weak and strong stochastic forcing. These configurations provide a benchmark for investigating whether the learned operator can accurately resolve the competition between dissipative dynamics and stochastic fluctuations. As illustrated in Figure~\ref{fig:Phi41}, PSMO accurately resolves the spatiotemporal fluctuations under both noise intensities, maintaining negligible prediction errors even under stronger stochastic forcing, whereas DLR-Net and NSPDE exhibit pronounced localized errors.

\begin{figure}[htbp]
    \centering
    \includegraphics[width=1\textwidth]{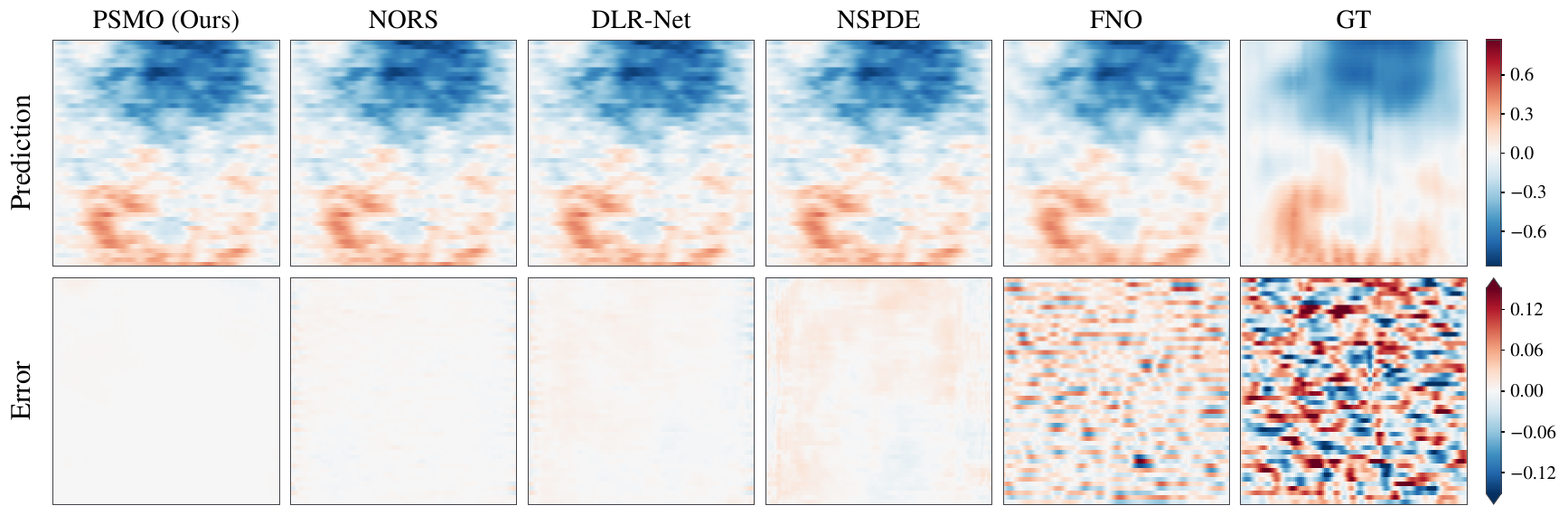}
    \caption{Visualization of predicted spatiotemporal solution fields (top) and corresponding pointwise errors (bottom) for the KPZ equation with $\sigma=1$ and $\lambda=0.5$.}
    \label{fig:KPZ}
\end{figure}

\paragraph{Example 3: Kardar--Parisi--Zhang equation.}
The Kardar--Parisi--Zhang (KPZ) equation is a canonical model for describing the stochastic growth and kinetic roughening of interfaces, with applications in surface deposition, crystal growth, and nonequilibrium statistical mechanics. The governing equation is formally expressed as
\begin{equation}
    \begin{cases} \partial_t u-\partial_{xx}u =\lambda(\partial_x u)^2+\sigma\xi, & (t,x)\in(0,0.05]\times[0,1],\\ u(0,x)=u_0(x), & x\in[0,1], \end{cases}
\end{equation}
with periodic boundary conditions, where $u(t,x)$ represents the interface height, the diffusion term accounts for surface smoothing, and the nonlinear gradient term describes slope-dependent interface growth. In contrast to the preceding regular SPDEs, the KPZ equation is singular under space-time white noise, as the squared spatial gradient is not classically well-defined. Renormalization is therefore required to obtain mathematically meaningful solutions. We consider the renormalized benchmark configuration with $\sigma=1$ and $\lambda=0.5$, which provides a challenging test of the ability of PSMO to resolve low-regularity stochastic dynamics involving nonlinear gradient interactions. As illustrated in Figure~\ref{fig:KPZ}, PSMO accurately captures the spatiotemporal structures of the KPZ solution with negligible visual errors. While NORS, DLR-Net, and NSPDE reproduce the dominant solution patterns, they exhibit more pronounced localized errors. In contrast, FNO and GT struggle to resolve fine-scale stochastic fluctuations, with GT exhibiting substantial oversmoothing. These results highlight the ability of PSMO to capture both large-scale solution structures and fine-scale stochastic fluctuations.

\begin{figure}[htbp]
    \centering
    \includegraphics[width=1\textwidth]{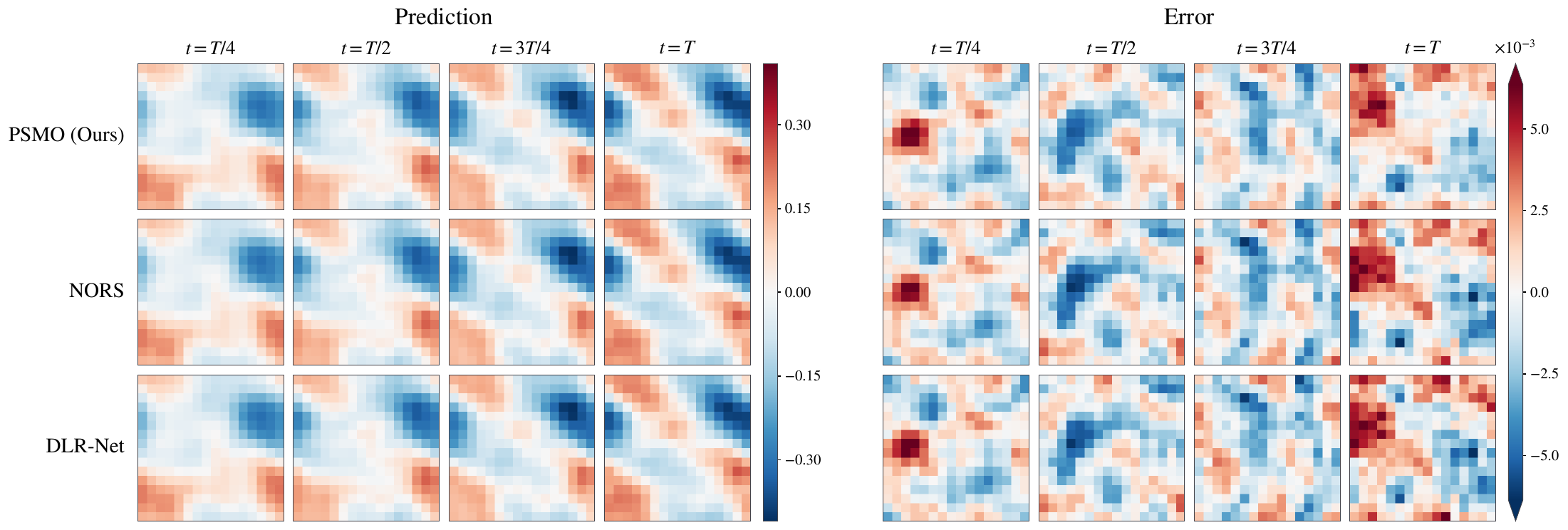}
    \caption{Visualization of predicted vorticity fields (left) and corresponding pointwise errors (right) for the two-dimensional stochastic Navier--Stokes equation.}
    \label{fig:NS}
\end{figure}

\paragraph{Example 4: stochastic Navier--Stokes equation.}
The stochastic incompressible Navier--Stokes (NS) equations describe the motion of viscous incompressible fluids subject to random external forcing and are fundamental to the study of fluid dynamics and uncertainty quantification in turbulent flows. In two spatial dimensions, the governing equations can be equivalently expressed in the vorticity formulation
\begin{equation}
    \begin{cases} \partial_t\omega-\nu\Delta\omega =-\boldsymbol v\cdot\nabla\omega+f+\sigma\xi, & (t,\boldsymbol{x})\in(0,1]\times[0,1]^2,\\ \omega(0,\boldsymbol{x})=\omega_0(\boldsymbol{x}), & \boldsymbol{x}\in[0,1]^2, \end{cases}
\end{equation}
with periodic boundary conditions, where $\omega=\partial_x v_2-\partial_y v_1$ denotes the vorticity and the incompressible velocity field $\boldsymbol v$ is recovered through the Biot--Savart law. The viscosity coefficient is set to $\nu=10^{-4}$, the noise intensity to $\sigma=0.005$, and the deterministic forcing is prescribed as
\begin{equation*}
    f(x,y)=0.1\bigl(\sin(2\pi(x+y))+\cos(2\pi(x+y))\bigr).
\end{equation*}
The stochastic forcing is driven by spatially correlated $Q$-Wiener noise. Unlike the preceding one-dimensional benchmarks, the NS equation involves nonlocal velocity--vorticity coupling and nonlinear transport in two spatial dimensions, providing a more demanding test of the ability of PSMO to capture spatial interactions and multiscale fluid dynamics. As shown in Figure~\ref{fig:NS}, all three methods capture the dominant spatial structures and temporal evolution of the vorticity field. However, PSMO generally exhibits smaller localized errors than NORS and DLR-Net, particularly at later prediction times. These observations are consistent with the quantitative results, demonstrating that PSMO maintains competitive predictive accuracy for two-dimensional stochastic fluid dynamics.

\begin{figure}[htbp]
    \centering
    \includegraphics[width=0.8\textwidth]{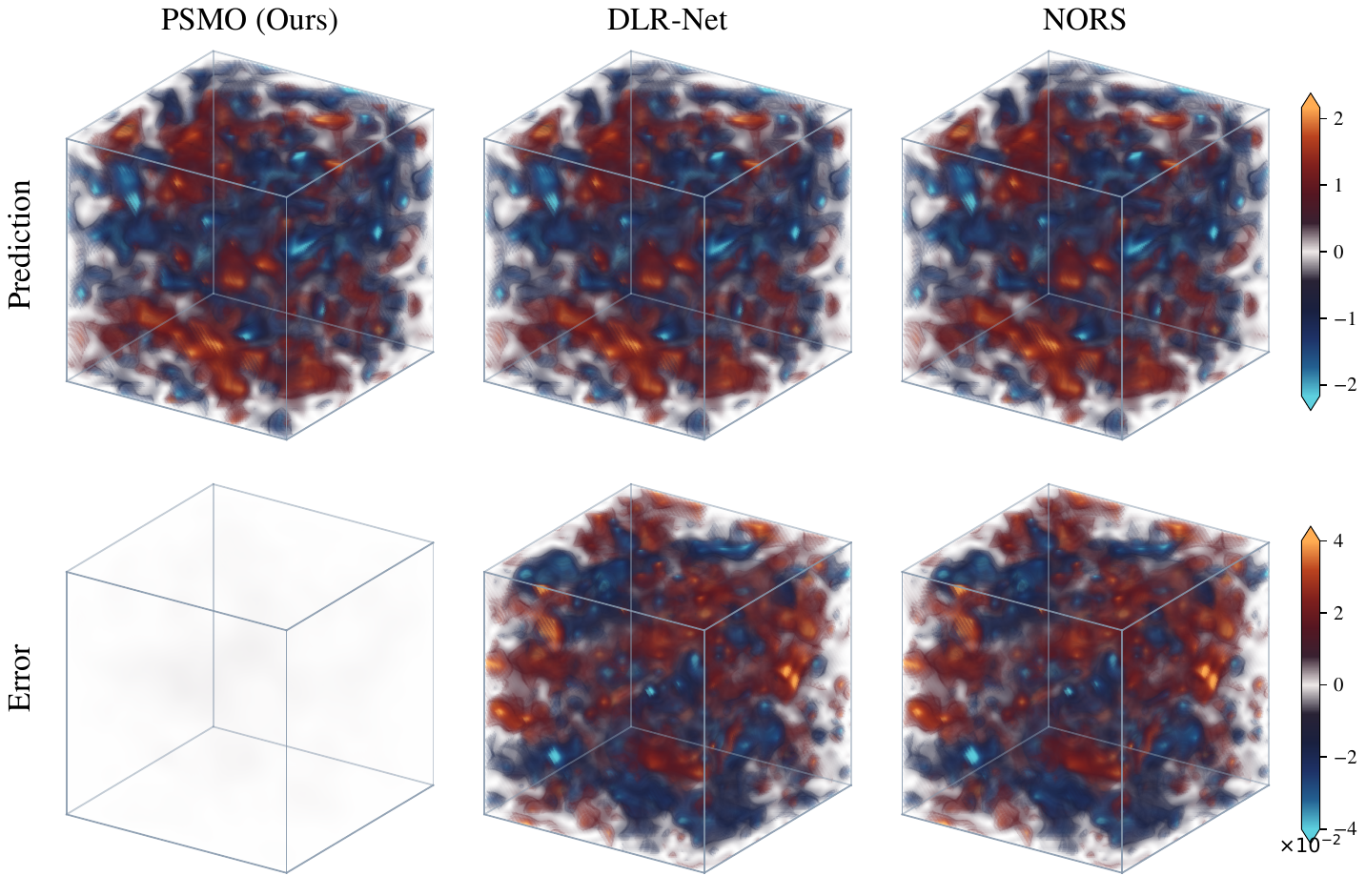}
    \caption{Volumetric visualization of predicted solution fields (top) and corresponding pointwise errors (bottom) for the three-dimensional stochastic $\Phi^4_3$ equation with $J=8$.}
    \label{fig:Phi43}
\end{figure}

\paragraph{Example 5: stochastic $\Phi^4_3$ model.}
The dynamical $\Phi^4_3$ model extends the previously introduced $\Phi^4_1$ model to three spatial dimensions and constitutes a prototypical singular SPDE in stochastic quantization and quantum field theory. Its governing equation is formally given by
\begin{equation}
    \begin{cases} \partial_t u-\Delta u=-u^3+\sigma\xi, & (t,\boldsymbol{x})\in(0,0.035]\times[-1,1]^3,\\ u(0,\boldsymbol{x})=0, & \boldsymbol{x}\in[-1,1]^3, \end{cases}
\end{equation}
with periodic boundary conditions. Unlike the one-dimensional model, the solution driven by space-time white noise in three spatial dimensions is distribution-valued, rendering the cubic nonlinearity ill-defined in the classical sense. A lattice-based renormalization procedure is therefore employed to generate the reference solutions, with time-dependent counterterms compensating for divergent contributions. We consider the benchmark configuration with noise intensity $\sigma=1$ and truncation degree $J=8$, discretized on a $17\times17\times17$ spatial grid with 256 temporal grid points. The combination of three-dimensional spatial interactions, singular stochastic dynamics, and increased computational demands provides a stringent benchmark for assessing the scalability and predictive accuracy of PSMO. As shown in Figure~\ref{fig:Phi43}, PSMO accurately captures the complex volumetric structures of the solution while substantially suppressing spatial prediction errors compared with DLR-Net and NORS. This demonstrates the effectiveness of PSMO in modeling three-dimensional stochastic dynamics and its ability to preserve fine-scale spatial structures in complex stochastic fields.

\subsection{Accuracy at What Cost?}
\paragraph{Parameter efficiency.}
We first investigate whether the accuracy gains of PSMO require an increase in model capacity. As reported in Table~\ref{tab:parameters}, PSMO achieves the smallest parameter count in four of the seven benchmark configurations. In particular, PSMO requires only 0.114 million trainable parameters for both the $\Phi^4_1$ and KPZ equations, while achieving substantially lower prediction errors than the competing methods. For the two KdV configurations, PSMO maintains a compact architecture despite not having the smallest parameter count. These results suggest that the predictive advantage of PSMO arises from its physics-guided segment memory design rather than simply increasing model capacity.

\begin{table}[htbp]
    \centering
    \caption{Comparison of the number of trainable parameters (in millions) across seven SPDE benchmark configurations. The smallest and second-smallest values are highlighted in \colorbox{bestgreen}{\textbf{green}} and \underline{underline}, respectively.
    }
	\label{tab:parameters}
    \begin{tabular}{lccccccc}
        \toprule
        \multirow{2}{*}{Method}
        & \multicolumn{2}{c}{KdV}
        & \multicolumn{2}{c}{$\Phi^4_1$}
        & KPZ
        & NS
        & $\Phi^4_3$ \\
        \cmidrule(lr){2-3}
        \cmidrule(lr){4-5}
        \cmidrule(lr){6-6}
        \cmidrule(lr){7-7}
        \cmidrule(lr){8-8}
        & Q-Wiener
        & Cylindrical
        & $\sigma=0.1$
        & $\sigma=1$
        & $\sigma=1,\lambda=0.5$
        & Q-Wiener
        & $J=8$ \\
        \midrule

        DeepONet
        & 1.738
        & 1.738
        & 4.395
        & 0.919
        & 0.902
        & 3.376
        & 10.079 \\

        FNO
        & 0.531
        & 0.826
        & 4.924
        & 1.646
        & 4.924
        & 6.302
        & 5.309 \\

        GT
        & \underline{0.204}
        & \underline{0.204}
        & 0.204
        & 0.204
        & 0.204
        & \underline{0.404}
        & \cellcolor{bestgreen}\textbf{0.154} \\

        NSPDE
        & 1.055
        & 1.055
        & 3.283
        & 3.283
        & 3.283
        & 4.201
        & \underline{0.787} \\

        NORS
        & 0.528
        & 0.528
        & 0.528
        & 0.528
        & 2.106
        & 2.101
        & 3.146 \\

        DLR-Net
        & \cellcolor{bestgreen}\textbf{0.133}
        & \cellcolor{bestgreen}\textbf{0.133}
        & \underline{0.133}
        & \underline{0.133}
        & \underline{0.133}
        & 0.527
        & 3.147 \\

        \midrule

        \textbf{PSMO}
        & 0.213
        & 0.213
        & \cellcolor{bestgreen}\textbf{0.114}
        & \cellcolor{bestgreen}\textbf{0.114}
        & \cellcolor{bestgreen}\textbf{0.114}
        & \cellcolor{bestgreen}\textbf{0.219}
        & 3.846 \\

        \bottomrule
    \end{tabular}
\end{table}

\paragraph{Training efficiency.}
We next examine whether the improved predictive accuracy of PSMO comes at the expense of increased training time. As reported in Table~\ref{tab:training_time}, PSMO achieves the shortest training time per epoch in six of the seven benchmark configurations and ranks second for the Navier--Stokes equations. Compared with GT, PSMO achieves training speedups ranging from approximately 12 to 199 times across the six benchmarks with available results. Notably, for the three-dimensional $\Phi^4_3$ equation, PSMO requires only 3.167 seconds per epoch, compared with 19.807 and 17.741 seconds for FNO and NSPDE, respectively. These results demonstrate that the improved predictive accuracy of PSMO does not come at the expense of increased per-epoch training cost on the evaluated benchmarks.

\begin{table}[htbp]
    \centering
    \caption{
        Comparison of training time per epoch (in seconds) across seven SPDE benchmark configurations. The shortest and second-shortest training times are highlighted in \colorbox{bestgreen}{\textbf{green}} and \underline{underline}, respectively.
    }
    \label{tab:training_time}
    \begin{tabular}{lccccccc}
        \toprule
        \multirow{2}{*}{Method}
        & \multicolumn{2}{c}{KdV}
        & \multicolumn{2}{c}{$\Phi^4_1$}
        & KPZ
        & NS
        & $\Phi^4_3$ \\
        \cmidrule(lr){2-3}
        \cmidrule(lr){4-5}
        \cmidrule(lr){6-6}
        \cmidrule(lr){7-7}
        \cmidrule(lr){8-8}
        & Q-Wiener
        & Cylindrical
        & $\sigma=0.1$
        & $\sigma=1$
        & $\sigma=1,\lambda=0.5$
        & Q-Wiener
        & $J=8$ \\
        \midrule

        DeepONet
        & \underline{0.087}
        & \underline{0.087}
        & \underline{0.093}
        & \underline{0.091}
        & \underline{0.086}
        & \cellcolor{bestgreen}\textbf{0.094}
        & \underline{4.059} \\

        FNO
        & 0.260
        & 0.265
        & 0.441
        & 0.169
        & 0.291
        & 1.719
        & 19.80 \\

        GT
        & 2.231
        & 2.229
        & 1.033
        & 1.108
        & 1.109
        & 19.51
        & >200 \\

        NSPDE
        & 0.796
        & 0.608
        & 0.341
        & 0.341
        & 0.341
        & 2.229
        & 17.74 \\

        NORS
        & 0.440
        & 0.440
        & 0.227
        & 0.228
        & 0.619
        & 1.029
        & 18.35 \\

        DLR-Net
        & 0.759
        & 0.757
        & 0.418
        & 0.347
        & 0.342
        & 2.085
        & 21.82 \\

        \midrule

        \textbf{PSMO}
        & \cellcolor{bestgreen}\textbf{0.062}
        & \cellcolor{bestgreen}\textbf{0.072}
        & \cellcolor{bestgreen}\textbf{0.086}
        & \cellcolor{bestgreen}\textbf{0.086}
        & \cellcolor{bestgreen}\textbf{0.077}
        & \underline{0.098}
        & \cellcolor{bestgreen}\textbf{3.167} \\

        \bottomrule
    \end{tabular}
\end{table}

\subsection{What Really Matters?}
The preceding results demonstrate that PSMO achieves substantial gains in predictive accuracy while maintaining competitive computational efficiency. To understand the sources of these gains, we conduct a cumulative ablation study and investigate the sensitivity of PSMO to two key aspects of its memory mechanism, namely memory width and temporal lag window. All experiments are conducted on the stochastic KdV equation driven by cylindrical Wiener noise.

\paragraph{Where do the accuracy gains come from?}
To understand how PSMO improves upon the underlying physical approximation, we begin with a cumulative ablation study that progressively introduces its learnable components. As shown in Table~\ref{tab:cumulative_ablation}, the physics-only approximation serves as the starting point, for which no standard deviation is reported owing to its deterministic nature given the input trajectories. While local snapshot-based correction reduces the prediction error by 12.34\%, incorporating lag memory yields a substantially larger reduction of 84.07\%, highlighting the importance of historical dependencies. Spectral memory further improves predictive accuracy by 12.09\%. A natural question then arises: does modeling interactions between consecutive fields offer additional benefits beyond snapshot-based memory? Introducing segment products and response increments further reduces the error by 27.25\%, supporting our central motivation that temporal segments provide complementary information for modeling stochastic field evolution. Collectively, these components reduce the prediction error by 91.07\% relative to the physics-only approximation.

\begin{table}[htbp]
    \centering
    \caption{Cumulative ablation study of PSMO on the stochastic KdV equation driven by cylindrical Wiener noise. Improvement denotes the relative error reduction with respect to the preceding configuration.}
    \label{tab:cumulative_ablation}
    \begin{tabular}{lcc}
        \toprule
        Cumulative model
        & Rel.$L^2$ error $\downarrow$
        & Improvement $\uparrow$ \\
        \midrule

        Physics only
        & 3.08e-02
        & -- \\

        + Local (snapshot)
        & 2.70e-02 \textpm{} 5.46e-06
        & $\textcolor{Maroon}{\uparrow}$ 12.34\% \\

        + Lag memory
        & 4.30e-03 \textpm{} 2.66e-05
        & $\textcolor{Maroon}{\uparrow}$ 84.07\% \\

        + Spectral memory
        & 3.78e-03 \textpm{} 5.47e-05
        & $\textcolor{Maroon}{\uparrow}$ 12.09\% \\

        \midrule

        + Segment products and response increments (Full)
        & \textbf{2.75e-03 \textpm{} 3.05e-05}
        & $\textcolor{Maroon}{\uparrow}$ 27.25\% \\

        \bottomrule
    \end{tabular}
\end{table}

\begin{figure}[htbp]
    \centering
    \includegraphics[width=0.8\textwidth]{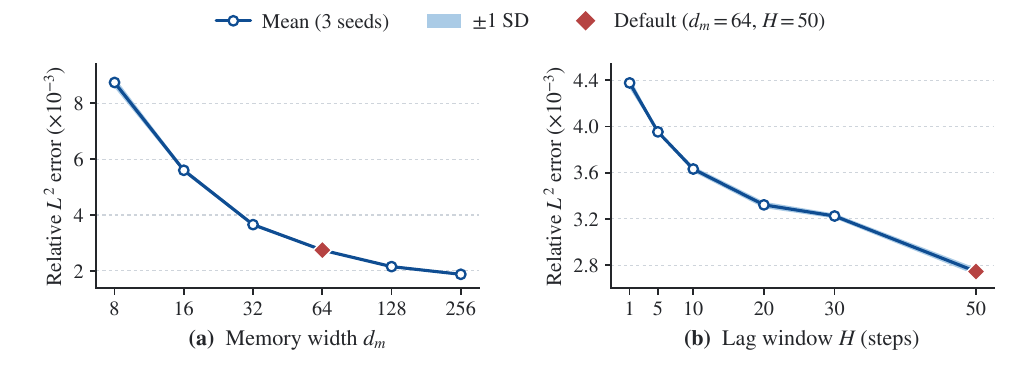}
    \caption{Sensitivity of PSMO to (a) memory width $d_m$ and (b) temporal lag window $H$ on the stochastic KdV equation driven by cylindrical Wiener noise. Solid lines and shaded regions represent the mean relative $L^2$ error and one standard deviation across three independent runs, respectively. Red diamonds indicate the default configuration ($d_m=64$, $H=50$).}
    \label{fig:kdv_sen}
\end{figure}

\paragraph{How wide should memory be?}
Having established the importance of memory in residual correction, we next investigate how its representational capacity affects predictive accuracy. To this end, we vary the memory width $d_m$ from 8 to 256 while keeping the remaining hyperparameters fixed. As illustrated in Figure~\ref{fig:kdv_sen}(a), increasing the memory width consistently reduces the relative $L^2$ error, with the most pronounced improvements occurring at smaller widths. However, the marginal gains gradually diminish as the memory width increases beyond 64. These observations suggest that a sufficiently expressive memory representation is essential for capturing stochastic field interactions, while further increasing its capacity yields progressively smaller benefits. We therefore adopt $d_m=64$ as a practical compromise between predictive accuracy and model complexity.

\paragraph{How far should memory reach?}
Beyond memory capacity, another fundamental question concerns how much historical information is needed for accurate prediction. We therefore vary the temporal lag window $H$ from 1 to 50 while fixing the memory width at $d_m=64$. As shown in Figure~\ref{fig:kdv_sen}(b), the prediction error decreases consistently as the lag window expands, with the lowest error achieved when the entire temporal history is retained. Interestingly, extending the lag window from 30 to 50 steps still yields a noticeable improvement, suggesting that temporally distant interactions provide useful information for residual correction. These findings support the importance of preserving long-range temporal dependencies in modeling stochastic field evolution.

\section{Discussions and Conclusions} \label{sec:conclusion}

In this work, we revisited the construction of memory for stochastic operator learning and proposed the Physics-guided Segment Memory Operator (PSMO). By combining physics-based approximation, segment-wise interaction modeling, and attention-free residual correction, PSMO achieves consistently improved predictive accuracy across seven SPDE benchmark configurations while maintaining competitive computational efficiency. Our theoretical analysis further characterizes the approximation errors and stability of the proposed framework and establishes sufficient conditions for convergence under discretization refinement. Beyond these results, several broader implications emerge from our investigation.

\paragraph{Beyond efficiency: what should memory retain?}
Much of the motivation behind linear attention lies in the efficient accumulation and retrieval of information. Our findings highlight an equally important aspect of memory design, namely the representation of information before aggregation. For evolving physical fields, two quantities may exhibit vanishing associations at both endpoints of a temporal interval while maintaining nonzero interactions throughout its interior. Our analysis shows that the joint variations of these quantities account for precisely the information missing from the endpoint average under piecewise linear interpolation. This observation is further supported by our ablation study, where incorporating segment products and response increments reduces the prediction error by an additional 27.25\% over snapshot-based memory. More broadly, these findings suggest that the choice of memory units deserves greater attention when adapting sequence modeling techniques to continuously evolving physical systems.

\paragraph{Beyond learning: what should physics provide?}
The role of physical knowledge in PSMO extends beyond providing an initial approximation to the solution. The intermediate response fields generated during the approximation process carry information about how stochastic forcing and nonlinear dynamics interact under physical propagation. Although these fields are ultimately combined into a single approximation, their individual evolution provides additional structure for learning the unresolved dynamics. By retaining and organizing these intermediate responses into temporal segments, PSMO exploits the governing equations to guide both the construction of the approximation and the representation of its residual dynamics. This perspective opens up opportunities to reconsider the intermediate quantities arising in conventional numerical methods as physically meaningful representations for operator learning.

\paragraph{Beyond benchmarks: where do we go next?}
Our investigation began with a simple question: \emph{what should memory retain when physical fields evolve?} Moving from snapshots to segments offers one answer, yet it also raises a more fundamental question about the temporal scales at \emph{which physical interactions should be represented.} In PSMO, the boundaries of each segment are determined by consecutive observations. However, physical processes evolve at their own characteristic time scales, which may vary across spatial locations, stochastic realizations, and stages of evolution. This observation motivates the exploration of adaptive memory representations whose temporal resolution is guided by the underlying dynamics. More broadly, we envision a closer interplay between numerical analysis and neural architecture design, where the mathematical structure of physical evolution informs how learning systems perceive, organize, and remember the past.

\section*{Data Availability}
The datasets used in this study are obtained from SPDEBench \cite{2026spdebench} and are publicly available at \url{https://doi.org/10.57967/hf/8682}. The implementation of PSMO is available from the corresponding author upon reasonable request.

\section*{Conflict of interest}
The authors declared that they have no conflict of interest.

\section*{Acknowledgments}
This work was supported by the National Natural Science Foundation of China (12671434, 12571391, 12271366)

\bibliography{references}

@book{da2014stochastic,
  title={Stochastic equations in infinite dimensions},
  author={Da Prato, Giuseppe and Zabczyk, Jerzy},
  year={2014},
  publisher={Cambridge University Press}
}

@inproceedings{katharopoulos2020transformers,
  title={Transformers are rnns: Fast autoregressive transformers with linear attention},
  author={Katharopoulos, Angelos and Vyas, Apoorv and Pappas, Nikolaos and Fleuret, Fran{\c{c}}ois},
  booktitle={International Conference on Machine Learning},
  pages={5156--5165},
  year={2020},
  organization={PMLR}
}

@inproceedings{schlag2021linear,
  title={Linear transformers are secretly fast weight programmers},
  author={Schlag, Imanol and Irie, Kazuki and Schmidhuber, J{\"u}rgen},
  booktitle={International Conference on Machine Learning},
  pages={9355--9366},
  year={2021},
  organization={PMLR}
}

@article{gu2021efficiently,
  title={Efficiently modeling long sequences with structured state spaces},
  author={Gu, Albert and Goel, Karan and R{\'e}, Christopher},
  journal={arXiv preprint arXiv:2111.00396},
  year={2021}
}

@inproceedings{li2021fourier,
title={Fourier Neural Operator for Parametric Partial Differential Equations},
author={Zongyi Li and Nikola Borislavov Kovachki and Kamyar Azizzadenesheli and Burigede liu and Kaushik Bhattacharya and Andrew Stuart and Anima Anandkumar},
booktitle={International Conference on Learning Representations},
year={2021}
}

@article{lu2021learning,
  title={Learning nonlinear operators via DeepONet based on the universal approximation theorem of operators},
  author={Lu, Lu and Jin, Pengzhan and Pang, Guofei and Zhang, Zhongqiang and Karniadakis, George Em},
  journal={Nature Machine Intelligence},
  volume={3},
  number={3},
  pages={218--229},
  year={2021},
  publisher={Nature Publishing Group UK, London}
}

@article{cao2021choose,
  title={Choose a transformer: Fourier or galerkin},
  author={Cao, Shuhao},
  journal={Advances in Neural Information Processing Systems},
  volume={34},
  pages={24924--24940},
  year={2021}
}

@inproceedings{gong2023deep,
  title={Deep latent regularity network for modeling stochastic partial differential equations},
  author={Gong, Shiqi and Hu, Peiyan and Meng, Qi and Wang, Yue and Zhu, Rongchan and Chen, Bingguang and Ma, Zhiming and Ni, Hao and Liu, Tie-Yan},
  booktitle={Proceedings of the AAAI Conference on Artificial Intelligence},
  volume={37},
  number={6},
  pages={7740--7747},
  year={2023}
}

@article{salvi2022neural,
  title={Neural stochastic pdes: Resolution-invariant learning of continuous spatiotemporal dynamics},
  author={Salvi, Cristopher and Lemercier, Maud and Gerasimovics, Andris},
  journal={Advances in Neural Information Processing Systems},
  volume={35},
  pages={1333--1344},
  year={2022}
}

@article{hu2022neural,
  title={Neural operator with regularity structure for modeling dynamics driven by SPDEs},
  author={Hu, Peiyan and Meng, Qi and Chen, Bingguang and Gong, Shiqi and Wang, Yue and Chen, Wei and Zhu, Rongchan and Ma, Zhi-Ming and Liu, Tie-Yan},
  journal={arXiv preprint arXiv:2204.06255},
  year={2022}
}

@inproceedings{2026spdebench,
  title     = {{SPDEBench}: An Extensive Benchmark for Learning Stochastic PDEs},
  author    = {Zhu, Yuantu and Li, Zheyan and Shi, Dai and Thompson, Luke and Nash, Oliver and Lara Rangel, Jose Miguel and Li, Siran and Chen, Bingguang and Zhu, Rongchan and Meng, Qi and Ni, Hao},
  booktitle = {Advances in Neural Information Processing Systems},
  year      = {2026}
}

@article{atzberger2007stochastic,
  title={A stochastic immersed boundary method for fluid-structure dynamics at microscopic length scales},
  author={Atzberger, Paul J and Kramer, Peter R and Peskin, Charles S},
  journal={Journal of Computational Physics},
  volume={224},
  number={2},
  pages={1255--1292},
  year={2007},
  publisher={Elsevier}
}

@article{kramer2008foundations,
  title={On the foundations of the stochastic immersed boundary method},
  author={Kramer, Peter R and Peskin, Charles S and Atzberger, Paul J},
  journal={Computer Methods in Applied Mechanics and Engineering},
  volume={197},
  number={25-28},
  pages={2232--2249},
  year={2008},
  publisher={Elsevier}
}

@article{kardar1986dynamic,
  title={Dynamic scaling of growing interfaces},
  author={Kardar, Mehran and Parisi, Giorgio and Zhang, Yi-Cheng},
  journal={Physical Review Letters},
  volume={56},
  number={9},
  pages={889},
  year={1986},
  publisher={APS}
}

@article{lord2014introduction,
  title={An introduction to computational stochastic PDEs},
  author={Lord, Gabriel J and Powell, Catherine E and Shardlow, Tony},
  journal={Cambridge Texts Appl. Math},
  volume={50},
  year={2014}
}

@article{klioba2025pathwise,
  title={Pathwise uniform convergence of time discretization schemes for SPDEs},
  author={Klioba, Katharina and Veraar, Mark},
  journal={IMA Journal of Numerical Analysis},
  volume={45},
  number={4},
  pages={2060--2131},
  year={2025},
  publisher={Oxford University Press}
}

@article{giles2015multilevel,
  title={Multilevel monte carlo methods},
  author={Giles, Michael B},
  journal={Acta numerica},
  volume={24},
  pages={259--328},
  year={2015},
  publisher={Cambridge University Press}
}

@article{barth2013multilevel,
  title={Multilevel Monte Carlo method for parabolic stochastic partial differential equations},
  author={Barth, Andrea and Lang, Annika and Schwab, Christoph},
  journal={BIT Numerical Mathematics},
  volume={53},
  number={1},
  pages={3--27},
  year={2013},
  publisher={Springer}
}

@article{cornalba2025multilevel,
  title={Multilevel Monte Carlo methods for the Dean--Kawasaki equation from fluctuating hydrodynamics},
  author={Cornalba, Federico and Fischer, Julian},
  journal={SIAM Journal on Numerical Analysis},
  volume={63},
  number={1},
  pages={262--287},
  year={2025},
  publisher={SIAM}
}

@article{kovachki2023neural,
  title={Neural operator: Learning maps between function spaces with applications to pdes},
  author={Kovachki, Nikola and Li, Zongyi and Liu, Burigede and Azizzadenesheli, Kamyar and Bhattacharya, Kaushik and Stuart, Andrew and Anandkumar, Anima},
  journal={Journal of Machine Learning Research},
  volume={24},
  number={89},
  pages={1--97},
  year={2023}
}

@article{jentzen2010taylor,
  title={Taylor expansions of solutions of stochastic
         partial differential equations with additive noise},
  author={Jentzen, Arnulf and Kloeden, Peter},
  journal={The Annals of Probability},
  volume={38},
  number={2},
  pages={532--569},
  year={2010}
}

@article{lord2013stochastic,
  title={Stochastic exponential integrators for the finite element discretization of SPDEs for multiplicative and additive noise},
  author={Lord, Gabriel J and Tambue, Antoine},
  journal={IMA Journal of Numerical Analysis},
  volume={33},
  number={2},
  pages={515--543},
  year={2013},
  publisher={OUP}
}

@article{jentzen2011higher,
  title={Higher order pathwise numerical approximations of SPDEs with additive noise},
  author={Jentzen, Arnulf},
  journal={SIAM Journal on Numerical Analysis},
  volume={49},
  number={2},
  pages={642--667},
  year={2011},
  publisher={SIAM}
}

@article{bermejo2024thermodynamics,
  title={Thermodynamics-informed super-resolution of scarce temporal dynamics data},
  author={Bermejo-Barbanoj, Carlos and Moya, Beatriz and Bad{\'\i}as, Alberto and Chinesta, Francisco and Cueto, El{\'\i}as},
  journal={Computer Methods in Applied Mechanics and Engineering},
  volume={430},
  pages={117210},
  year={2024},
  publisher={Elsevier}
}

@article{soto2024complete,
  title={Complete flow characterization from snapshot PIV, fast probes and physics-informed neural networks},
  author={Soto, Alvaro Moreno and G{\"u}emes, Alejandro and Discetti, Stefano},
  journal={Computer Methods in Applied Mechanics and Engineering},
  volume={419},
  pages={116652},
  year={2024},
  publisher={Elsevier}
}

@article{li2024physics,
  title={Physics-informed neural operator for learning partial differential equations},
  author={Li, Zongyi and Zheng, Hongkai and Kovachki, Nikola and Jin, David and Chen, Haoxuan and Liu, Burigede and Azizzadenesheli, Kamyar and Anandkumar, Anima},
  journal={ACM/IMS Journal of Data Science},
  volume={1},
  number={3},
  pages={1--27},
  year={2024},
  publisher={ACM, New York, NY}
}

@article{mandl2026physics,
  title={Physics-informed time-integrated DeepONet: Temporal tangent space operator learning for high-accuracy inference},
  author={Mandl, Luis and Nayak, Dibyajyoti and Ricken, Tim and Goswami, Somdatta},
  journal={Computer Methods in Applied Mechanics and Engineering},
  volume={455},
  pages={118917},
  year={2026},
  publisher={Elsevier}
}

@article{ovadia2024vito,
  title={Vito: Vision transformer-operator},
  author={Ovadia, Oded and Kahana, Adar and Stinis, Panos and Turkel, Eli and Givoli, Dan and Karniadakis, George Em},
  journal={Computer Methods in Applied Mechanics and Engineering},
  volume={428},
  pages={117109},
  year={2024},
  publisher={Elsevier}
}

@article{song2027time,
  title={Time-attentional neural operator for solving time-dependent partial differential equations},
  author={Song, Yanjie and Yuan, Biao and Yang, He and Zhang, Jize and Wang, He and Chen, Xiaohui},
  journal={Computer Methods in Applied Mechanics and Engineering},
  volume={463},
  pages={119374},
  year={2027},
  publisher={Elsevier}
}

@article{cheng2026mamba,
  title={Mamba neural operator: Who wins? transformers vs. state-space models for pdes},
  author={Cheng, Chun-Wun and Huang, Jiahao and Zhang, Yi and Yang, Guang and Sch{\"o}nlieb, Carola-Bibiane and Aviles-Rivero, Angelica I},
  journal={Journal of Computational Physics},
  volume={548},
  pages={114567},
  year={2026},
  publisher={Elsevier}
}

@InProceedings{pmlr-v235-wu24r,
  title = 	 {Transolver: A Fast Transformer Solver for {PDE}s on General Geometries},
  author =       {Wu, Haixu and Luo, Huakun and Wang, Haowen and Wang, Jianmin and Long, Mingsheng},
  booktitle = 	 {Proceedings of the 41st International Conference on Machine Learning},
  pages = 	 {53681--53705},
  year = 	 {2024},
  editor = 	 {Salakhutdinov, Ruslan and Kolter, Zico and Heller, Katherine and Weller, Adrian and Oliver, Nuria and Scarlett, Jonathan and Berkenkamp, Felix},
  volume = 	 {235},
  series = 	 {Proceedings of Machine Learning Research},
  month = 	 {21--27 Jul},
  publisher =    {PMLR}
}

@inproceedings{luotransolver++,
  title={Transolver++: An Accurate Neural Solver for PDEs on Million-Scale Geometries},
  author={Luo, Huakun and Wu, Haixu and Zhou, Hang and Xing, Lanxiang and Di, Yichen and Wang, Jianmin and Long, Mingsheng},
  booktitle={Forty-second International Conference on Machine Learning}
}

@article{nistInterpolation,
  title={NIST digital library of mathematical functions},
  author={Lozier, Daniel W},
  journal={Annals of Mathematics and Artificial Intelligence},
  volume={38},
  number={1},
  pages={105--119},
  year={2003},
  publisher={Springer}
}

@article{emmrich1999discrete,
  title={Discrete versions of Gronwall's lemma and their application to the numerical analysis of parabolic problems},
  author={Emmrich, Etienne},
  year={1999},
  publisher={Techn. Univ.}
}

@book{durrett2019probability,
  title={Probability: theory and examples},
  author={Durrett, Rick},
  volume={49},
  year={2019},
  publisher={Cambridge university press}
}

@article{vaswani2017attention,
  title={Attention is all you need},
  author={Vaswani, Ashish and Shazeer, Noam and Parmar, Niki and Uszkoreit, Jakob and Jones, Llion and Gomez, Aidan N and Kaiser, {\L}ukasz and Polosukhin, Illia},
  journal={Advances in neural information processing systems},
  volume={30},
  year={2017}
}

@article{cheng2025pde,
  title={PDE solvers should be local: Fast, stable rollouts with learned local stencils},
  author={Cheng, Chun-Wun and Dong, Bin and Sch{\"o}nlieb, Carola-Bibiane and Aviles-Rivero, Angelica I},
  journal={arXiv preprint arXiv:2509.26186},
  year={2025}
}

@article{um2020solver,
  title={Solver-in-the-loop: Learning from differentiable physics to interact with iterative pde-solvers},
  author={Um, Kiwon and Brand, Robert and Fei, Yun Raymond and Holl, Philipp and Thuerey, Nils},
  journal={Advances in Neural Information Processing Systems},
  volume={33},
  pages={6111--6122},
  year={2020}
}

@article{wei2026inc,
  title={INC: An indirect neural corrector for auto-regressive hybrid PDE solvers},
  author={Wei, Hao and Franz, Aleksandra and List, Bjoern and Thuerey, Nils},
  journal={Advances in Neural Information Processing Systems},
  volume={38},
  pages={110182--110216},
  year={2026}
}

@article{ma2026physics,
  title={Physics-guided correction for operator learning under model misspecification},
  author={Ma, Lei and Boull{\'e}, Nicolas and Yang, Yu-Sen and Wu, Hao and Guo, Ling},
  journal={arXiv preprint arXiv:2606.03469},
  year={2026}
}
\bibliographystyle{plainnat}

\newpage
\appendix
\onecolumn
\flushbottom
\addtocontents{toc}{\protect\setcounter{tocdepth}{2}}

{\centering\Large\bfseries
Linear Attention Is Not All You Need:\\ Rethinking Field Memory for Stochastic PDEs -- Appendix\par}
\label{sec:appendix}

\noindent\rule{\textwidth}{0.6pt}\par
\begingroup
\renewcommand{\contentsname}{{\Large Contents}}
\let\appendixtocaddvspace\addvspace
\renewcommand{\addvspace}[1]{\appendixtocaddvspace{0.65em}}
\tableofcontents
\endgroup
\noindent\rule{\textwidth}{0.6pt}

\counterwithin{table}{section}
\section{Notation}\label{app:notation}
In this section, we summarize the notation and matrix dimensions used throughout the paper. For clarity, we flatten spatial grids into column vectors and list projection weights in output-by-input order. Table~\ref{tab:notation} provides a comprehensive overview of the symbols, their dimensions or types, and their meanings.

\begingroup
\normalsize
\setlength{\tabcolsep}{12pt}
\renewcommand{\arraystretch}{1.12}
\newcommand{\notationgroup}[1]{\multicolumn{3}{@{}l}{\textbf{#1}}\\*[2pt]}
\begin{longtable}{@{}lll@{}}
\caption{Notation and matrix dimensions for one realization.}\label{tab:notation}\\
\toprule
\textbf{Symbol} & \textbf{Dimension or type} & \textbf{Meaning}\\
\midrule
\endfirsthead
\caption[]{Notation and matrix dimensions for one realization (continued).}\\
\toprule
\textbf{Symbol} & \textbf{Dimension or type} & \textbf{Meaning}\\
\midrule
\endhead
\bottomrule
\endfoot
\notationgroup{Grid and physical responses}
$M,N,N_{\rm phys}$ & Integers & Steps, output sites and physical grid sites\\
$h,t_n,T$ & Scalars & Step size, time $nh$ and final time $Mh$\\
$\mathbf u_n,\widehat{\mathbf u}_n,\mathbf W_n$ & $\mathbb R^N$ & Target, prediction and sampled driving path\\
$\Delta\mathbf W_{0:M-1}$ & $\mathbb R^{M\times N}$ & Driving increments on the output grid\\
$S,P$ & $\mathbb R^{N_{\rm phys}\times N_{\rm phys}}$ & Propagators for the state and source increment\\
$\mathcal H_h$ & $\mathbb R^{M\times N_{\rm phys}}\to\mathbb R^{(M+1)\times N_{\rm phys}}$ & Source response including the zero initial field\\
$Z_n,A_n,C_n$ & $\mathbb R^{N_{\rm phys}}$ & Linear, first-order and second-order responses\\
$D_n,E_n,B_n$ & $\mathbb R^{N_{\rm phys}}$ & Third-order terms and the full baseline\\
\addlinespace[4pt]
\notationgroup{Token attention}
$d_x,d_k,d_v$ & Integers & Widths of tokens, queries (or keys) and values\\
$\mathbf x_j,\mathbf q_j^{\rm tok},\mathbf k_j,\mathbf v_j$ & $\mathbb R^{d_x},\mathbb R^{d_k},\mathbb R^{d_k},\mathbb R^{d_v}$ & Token and its query, key and value\\
$\mathbf W_Q,\mathbf W_K$ & $\mathbb R^{d_k\times d_x}$ & Query and key projections\\
$\mathbf W_V$ & $\mathbb R^{d_v\times d_x}$ & Value projection\\
$\mathbf M_n^{\rm tok},\mathbf y_n$ & $\mathbb R^{d_k\times d_v},\mathbb R^{d_v}$ & Token memory and retrieved value\\
\addlinespace[4pt]
\notationgroup{Field moments}
$\mathbf K_j,\mathbf V_j$ & $\mathbb R^{N\times d_k},\mathbb R^{N\times d_v}$ & Key and value fields with one row per site\\
$\mathbf D_w$ & $\mathbb R^{N\times N}$ & Diagonal matrix of spatial quadrature weights\\
$\mathbf M_j,\mathbf S_n$ & $\mathbb R^{d_k\times d_v}$ & Instantaneous field moment and cumulative sum\\
$\mathbf T_j,\mathbf Q_j,\mathbf J_j$ & $\mathbb R^{d_k\times d_v}$ & Two polynomial coefficients and the segment average\\
\addlinespace[4pt]
\notationgroup{Segment representation}
$d,m$ & Integers & Spatial dimension and number of factor pairs\\
$d_m,K_{\mathrm{fft}}$ & Integers & Memory width and number of stored Fourier modes\\
$v_{a,n},g_{a,n},G_n$ & $\mathbb R^N$ & Two factors of pair $a$ and the aggregate response factor\\
$\mathcal J_n(v,g),\mathcal P_n$ & $\mathbb R^N$ & Pointwise segment average and signed sum over pairs\\
$\mathbf X_n,\widetilde{\mathbf X}_n$ & $\mathbb R^{N\times12}$ & Raw and standardized channels at the right endpoint\\
$\mathbf X_{1:M}$ & $\mathbb R^{M\times N\times12}$ & Complete sequence of segments\\
$\operatorname{vec}(\widetilde{\mathbf X}_n^{(1:8)})$ & $\mathbb R^{8N}$ & First eight channels flattened over all sites\\
\addlinespace[4pt]
\notationgroup{Nonlinear lag memory}
$P_h,P_0$ & $\mathbb R^{d_m\times 8N},\mathbb R^{d_m\times N}$ & Segment and initial-field projections\\
$\mathbf h_j,\mathbf m_n$ & $\mathbb R^{d_m}$ & Segment embedding and accumulated memory\\
$\mathbf L_\ell,\mathbf I_n$ & $\mathbb R^{d_m}$ & Lag weights and initial-field weights\\
$[(\mathbf L_\ell)^\top]_\ell,[(\mathbf I_n)^\top]_n$ & $\mathbb R^{M\times d_m}$ & Tables indexed by lag and prediction time, respectively\\
 $[(\mathbf L_{n-j})_a]_{n,j}$ & $\mathbb R^{M\times M}$ & One Toeplitz matrix per coordinate, zero for $j>n$\\
$P_q,P_o$ & $\mathbb R^{N\times d_m}$ & Projections from latent coordinates to the grid\\
$P_s$ & $\mathbb R^{d_m\times N}$ & Projection of the spatial product into latent coordinates\\
$\mathbf q_n,\mathcal D\mathbf q_n$ & $\mathbb R^N$ & Retrieved field and its spatial difference\\
$\mathcal D$ & $\mathbb R^{N\times N}$ & Sum of circular shift differences scaled by $\frac{1}{\sqrt d}$\\
\addlinespace[4pt]
\notationgroup{Spectral and local readouts}
$P_{\rm spec},P_{\rm loc}$ & $\mathbb R^{1\times12},\mathbb R^{1\times8}$ & Shared channel projections at one site\\
$\mathcal F$ & $\mathbb C^{K_{\mathrm{fft}}\times N}$ & Fourier matrix for the stored modes of a real input\\
$p_j,\mathcal Fp_j$ & $\mathbb R^N,\mathbb C^{K_{\mathrm{fft}}}$ & Mixed field and its stored Fourier coefficients\\
$[\phi_b(\ell)]_{\ell b}$ & $\mathbb R^{M\times6}$ & Temporal basis matrix with lags as rows\\
$[a_{bk}]_{bk}$ & $\mathbb C^{6\times K_{\mathrm{fft}}}$ & Learned coefficients with modes as columns\\
$[\kappa_k(\ell)]_{\ell k}$ & $\mathbb C^{M\times K_{\mathrm{fft}}}$ & Product of the basis and coefficient matrices\\
$\mathcal T_\ell$ & $\mathbb R^{N\times N}$ & Spatial action of the spectral kernel at lag $\ell$\\
$(d_\ell)_{\ell=-2}^{2}$ & $\mathbb R^5$ & Weights on neighboring driving increments\\
$R_n^{\rm mem},R_n^{\rm spec},R_n^{\rm loc}$ & $\mathbb R^N$ & Three corrections before scaling and gating\\
$\mu_n,s_{\rm res},\gamma(r)$ & $\mathbb R^N,\mathbb R,\mathbb R$ & Residual mean, residual scale and memory gate\\
\addlinespace[4pt]
\notationgroup{Error, stability and convergence}
$\mathcal R_\theta(\mathbf X,\mathbf u_0)$ & $\mathbb R^{M\times N}$ & Full correction in the units of the target\\
$U_n,\operatorname{Res}_h(V)_n$ & $\mathbb R^N$ & Discrete solution and equation defect on a common grid\\
$L_1,L_2,L_3,L_f$ & Scalars & Derivative bounds for the source and factor sensitivity\\
$H,K,K_0$ & Scalars & Norm of $\mathcal H_h$ and bounds on $S^jP$ and $S^j$\\
$\Lambda,I_*,\Gamma,D_*$ & Scalars & Bounds for the lag, initial, spectral and local weights\\
$p_i,a_X,a_0$ & Scalars & Projection norm and inverse normalization scales\\
$c_B,c_X,L_X,L_0$ & Scalars & Baseline, encoder and two readout sensitivity bounds\\
$\rho,\Pi_\rho,Q_\rho$ & Mesh pair and two maps & Grid resolution, sampling and reconstruction\\
$\epsilon_\rho,\xi_\rho,b_\rho(z)$ & Scalars & Response, factor and learned correction errors\\
\end{longtable}
\par\vspace{0pt plus 16pt}
\endgroup

\section{Equation-Specific Realizations of PSMO}\label{app:physics}
In this section, we specify the maps $S$ and $P$ in Equation~\eqref{eq:propagation}, the sources in Equation~\eqref{eq:responses}, and the factors in Equation~\eqref{eq:pairs} for each equation. All spatial grids are periodic. We suppress the time index when an operation is applied at every time level. For a bilinear form $F$ with $\mathcal N(z)=F(z,z)$, we first expand
\begin{equation*}
    \mathcal N(Z+\varepsilon A)=F(Z,Z)+\varepsilon\big(F(Z,A)+F(A,Z)\big)+\varepsilon^2F(A,A).
\end{equation*}
The coefficient of $\varepsilon$ is $\mathcal N'(Z)A$, while that of $\varepsilon^2$ is $\frac{1}{2}\mathcal N''(Z)(A,A)$. Substituting these expressions into Equation~\eqref{eq:responses} gives
\begin{equation}\label{eq:bilinear}
    \begin{aligned} A&=\mathcal H_h\bigl(F(Z,Z)\bigr), & C&=\mathcal H_h\bigl(F(Z,A)+F(A,Z)\bigr),\\ D&=\mathcal H_h\bigl(F(A,A)\bigr), & E&=\mathcal H_h\bigl(F(Z,C)+F(C,Z)\bigr). \end{aligned}
\end{equation}
The two terms in each mixed response coincide for a symmetric flux. For transport, the two arguments play different roles.

\subsection{Stochastic Korteweg--de Vries Equation}
For both the $Q$-Wiener and cylindrical noise settings, the physical approximation is based on
\begin{equation*}
    \mathrm du=\bigl(-0.1\,\partial_x^3u+3\,\partial_x(u^2)\bigr)\mathrm dt+0.1\,\mathrm dW.
\end{equation*}
The initial field is fixed in the former setting and varies across samples in the latter. We use $N=256$ and $M=50$ prediction steps of length $h=0.001$, giving $T=Mh=0.05$. For integer mode $k$, let $\zeta_k=2\pi k$, $\lambda_k=-0.1(i\zeta_k)^3$, and $\chi_k=\mathbf 1_{\{|k|<\frac{N}{3}\}}$. Treating the dispersive term by the trapezoidal rule and truncating high frequencies gives the Fourier multipliers
\begin{equation*}
    P_k=\frac{\chi_k}{1-\frac{h\lambda_k}{2}},\quad S_k=\left(1+\frac{h\lambda_k}{2}\right)P_k,\quad \widehat{\mathcal D_x z}_k=i\zeta_k\chi_k\widehat z_k.
\end{equation*}
Substituting the symmetric flux $F(a,b)=3\mathcal D_x(ab)$ into Equation~\eqref{eq:bilinear} yields
\begin{equation*}
    A=\mathcal H_h\bigl(3\mathcal D_x(Z^2)\bigr),\quad C=\mathcal H_h\bigl(6\mathcal D_x(ZA)\bigr),\quad D+E=\mathcal H_h\bigl(3\mathcal D_x(A^2+2ZC)\bigr).
\end{equation*}
For the segment interaction we take $v=-6Z$ and $g=\mathcal D_x Z$, giving $\mathcal P_n=6\mathcal J_n(Z,\mathcal D_x Z)$. The continuous identity $3\partial_x(Z^2)=6Z\partial_xZ$ motivates this choice. With Fourier truncation, differentiating the product and multiplying by a truncated derivative can give different discrete fields.

\subsection{Stochastic Navier--Stokes Equation}
We predict the vorticity $\omega$ in two spatial dimensions. Let $\psi=(-\Delta)^{-1}\omega$ on nonzero modes and $\boldsymbol v(\omega)=(\partial_y\psi,-\partial_x\psi)$. The vorticity equation is
\begin{equation*}
    \mathrm d\omega=\bigl(\nu\Delta\omega-\boldsymbol v(\omega)\cdot\nabla\omega+f\bigr)\mathrm dt+0.005\,\mathrm dW, \quad f(x,y)=0.1\Bigl(\sin\bigl(2\pi(x+y)\bigr)+\cos\bigl(2\pi(x+y)\bigr)\Bigr),
\end{equation*}
with $\nu=10^{-4}$, $h=0.01$, and $M=100$. We interpolate the initial field and forcing from the $16\times16$ output grid to a $32\times32$ auxiliary grid by splitting Nyquist coefficients equally between the two signs and padding the Fourier coefficients with zeros. Integrating the heat semigroup over one step for a constant source gives, for angular wavevector $k$ and $|k|^2=k_x^2+k_y^2$,
\begin{equation*}
    S_k=e^{-\nu h|k|^2},\quad P_k=\frac{1-e^{-\nu h|k|^2}}{\nu h|k|^2}\quad(|k|^2>0),\quad P_{k=0}=1.
\end{equation*}
Let $\Pi$ retain integer modes of magnitude below $\frac{32}{3}$ along each axis. We set the Nyquist derivative and the zero Fourier mode of the velocity to zero. The discrete transport term is generated by
\begin{equation*}
    F(a,b)=-\Pi\bigl(\boldsymbol v(\Pi a)\cdot\nabla(\Pi b)\bigr).
\end{equation*}
We evaluate all four responses in Equation~\eqref{eq:bilinear} on the auxiliary grid. In $C$, for example, $F(Z,A)$ transports the first response by the velocity induced by $Z$, while $F(A,Z)$ transports $Z$ by the velocity induced by $A$. Replacing their sum by twice either term would discard one of these effects.

We recover the velocity and vorticity gradient on the auxiliary grid and restrict them and the response fields to every second site along each axis. With $Z$ denoting the linear vorticity response, we pair $v_a=\boldsymbol v(Z)_a$ with $g_a=\partial_a Z$ for $a=x,y$ on the output grid. Thus $\mathcal P_n=-\mathcal J_n(v_x,g_x)-\mathcal J_n(v_y,g_y)$ and $G=(g_x+g_y)/{\sqrt{2}}$. This construction requires no solution observations on the auxiliary grid.

\subsection{Stochastic \texorpdfstring{$\Phi^4_1$}{Phi4} Model}\label{app:phi}
We consider the cubic reaction equation
\begin{equation*}
    \mathrm du=(\Delta u+3u-u^3)\,\mathrm dt+\sigma\,\mathrm dW,\quad \sigma\in\{0.1,1\}.
\end{equation*}
Both noise intensities use $N=128$, $h=0.001$, and $M=50$. With $\Delta x=\frac{1}{N}$ and periodic indexing, we define
\begin{equation*}
    (\Delta_{\rm fd} z)_i=\frac{z_{i+1}-2z_i+z_{i-1}}{(\Delta x)^2}, \quad (\mathcal D_{\rm fd} z)_i=\frac{z_{i+1}-z_{i-1}}{2\Delta x}.
\end{equation*}
Implicit treatment of diffusion gives $S=P=(I-h\Delta_{\rm fd})^{-1}$. Since the first two derivatives of the reaction are $3-3Z^2$ and $-6Z$, respectively, Equation~\eqref{eq:responses} gives
\begin{equation*}
    A=\mathcal H_h(3Z-Z^3),\quad C=\mathcal H_h\bigl((3-3Z^2)A\bigr),\quad D+E=\mathcal H_h\bigl((3-3Z^2)C-3ZA^2\bigr).
\end{equation*}
The factorization $3Z-Z^3=-(Z^2-3)Z$ gives $v=Z^2-3$ and $g=Z$. We interpolate the endpoint values of $Z^2-3$ and $Z$ separately. Consequently, the fifth and sixth channels are $\mathcal J_n(3-Z^2,Z)$ and $\mathcal J_n(Z,\mathbf W)$, while the second and seventh channels coincide.

\subsection{Kardar--Parisi--Zhang Equation}
For the spatial discretization used here, the physical approximation includes a fixed renormalization constant in the drift. We use
\begin{equation*}
    \mathrm du=\Bigl(\Delta u+\lambda\bigl((\partial_xu)^2-32\bigr)\Bigr)\mathrm dt+\mathrm dW,\quad \lambda=\frac{1}{2}.
\end{equation*}
We use the grid, time step, number of steps, and implicit heat propagator of Appendix~\ref{app:phi}. Writing $g=\mathcal D_{\rm fd} Z$, the first variation of the squared gradient along $A$ is $2g\,\mathcal D_{\rm fd} A$. The second variation contributes $2(\mathcal D_{\rm fd} A)^2$. Applying Equation~\eqref{eq:responses} gives
\begin{equation*}
    \begin{aligned} &A=\mathcal H_h\bigl(\lambda(g^2-32)\bigr), \quad C=\mathcal H_h(2\lambda g\,\mathcal D_{\rm fd} A),\\ &D+E=\mathcal H_h\Bigl(\lambda\bigl((\mathcal D_{\rm fd} A)^2+2g\,\mathcal D_{\rm fd} C\bigr)\Bigr). \end{aligned}
\end{equation*}
Equivalently, one may evaluate the responses with unit coupling and multiply the successive orders by $\frac{1}{2}$, $\frac{1}{4}$, and $\frac{1}{8}$. The constant enters $A$ directly and influences later orders through the resulting responses. We therefore use $v=-\frac{g}{2}$ for the gradient interaction, with no additional subtraction in $\mathcal P_n$.

\subsection{Stochastic \texorpdfstring{$\Phi^4_3$}{Phi4(3)} Model}\label{app:phi3}
On the periodic grid with truncation $J=8$, we use the discrete counterpart of
\begin{equation*}
    \mathrm du=\bigl(\Delta u+m(t)u-u^3\bigr)\,\mathrm dt+\mathrm dW,\quad u(0)=0.
\end{equation*}
The mass coefficient $\beta_n$ at $t_n$ is precomputed from the public SPDEBench solver configuration. The same configuration determines the implicit heat propagator $P_{\rm heat}$, whose multiplier at three-dimensional Fourier mode $k$ is $(1+h\lambda_k)^{-1}$, where $\lambda_k$ is the symbol of the negative discrete Laplacian. Taking $S=P=P_{\rm heat}$ in Equation~\eqref{eq:propagation} gives
\begin{equation}\label{eq:phi3-propagation}
    \begin{alignedat}{2} &Z_{n+1}=P_{\rm heat}(Z_n+\Delta\mathbf W_n), \quad &Z_0=0,\\ &(\mathcal H_h b)_{n+1}=P_{\rm heat}\bigl((\mathcal H_h b)_n+hb_n\bigr), \quad &(\mathcal H_h b)_0&=0. \end{alignedat}
\end{equation}
The source $b_n$ is evaluated at the left endpoint $t_n$. For $\mathcal N_n(z)=\beta_n z-z^3$, we have $\mathcal N_n'(Z_n)=\beta_n-3Z_n^2$ and $\mathcal N_n''(Z_n)=-6Z_n$. Substituting these derivatives into Equation~\eqref{eq:responses} gives
\begin{equation}\label{eq:phi3-responses}
    A=\mathcal H_h\bigl(\mathcal N(Z)\bigr),\quad C=\mathcal H_h\bigl(\mathcal N'(Z)A\bigr),\quad D+E=\mathcal H_h\bigl(\mathcal N'(Z)C-3ZA^2\bigr).
\end{equation}
Here $\mathcal N(Z)$ denotes the sequence with entries $\mathcal N_n(Z_n)$, and products in the source are taken at each time and spatial site. We assemble the baseline by Equation~\eqref{eq:baseline}.

At each endpoint, the reaction factors as $\mathcal N_n(Z_n)=-(Z_n^2-\beta_n)Z_n$. Using $v_n=Z_n^2-\beta_n$ and $g_n=Z_n$ in Equation~\eqref{eq:pairs} gives $\mathcal P_n=\mathcal J_n(\beta-Z^2,Z)$. The driving interaction is $\mathcal J_n(Z,\mathbf W)$. Both products use the endpoint factors in Equation~\eqref{eq:pointwise}, and the remaining channels follow Equation~\eqref{eq:channels}.

\section{Additional Architectural and Implementation Details}\label{app:architecture}
In this section, we provide additional architectural and implementation details of PSMO, including input preparation, normalization, latent projections, parameter initialization, spectral convolution, and computational complexity.
\subsection{Input Preparation and Normalization}
The seven configurations share the same architecture and use separately trained parameters. No equation identifier is supplied to the network. For one-dimensional data we remove the repeated periodic endpoint and difference the driving path in time. For the vorticity data we discard the trailing zero and accumulate the increments from zero. We compute the physical responses in double precision and convert them to single precision for the network.

Let $\langle\cdot\rangle_{n,i}$ denote the average over time and space. For channel $c$ at site $i$, define
\begin{equation*}
    \overline X_{nic}=\mathbb{E}_{\mathrm{tr}}[X_{nic}],\quad s_c^2=\left\langle\mathbb{E}_{\mathrm{tr}}[(X_{nic}-\overline X_{nic})^2]\right\rangle_{n,i}, \quad \widetilde X_{nic}=\frac{X_{nic}-\overline X_{nic}}{\max(s_c,10^{-7})}.
\end{equation*}
We center the initial field at each site and use a single scale over samples and sites with the same lower bound. For $e_{ni}=u_{ni}-B_{ni}$, we use $\mu_{ni}=\mathbb{E}_{\mathrm{tr}}[e_{ni}]$ and $s_{\rm res}^2=\langle\mathbb{E}_{\mathrm{tr}}[(e_{ni}-\mu_{ni})^2]\rangle_{n,i}$. All means, scales, and the gate in Equation~\eqref{eq:prediction} remain fixed at inference.

\subsection{Latent Projections and Initialization}
The projections $P_h$ and $P_0$ map $8N$ and $N$ inputs, respectively, to width $d_m=64$. The residual network in Equation~\eqref{eq:readout} has two layers with a SiLU activation between them. We scale its final weight matrix by $0.05$ at initialization. The maps $P_q$ and $P_o$ return fields on $N$ sites, and $P_s$ compresses a field to width 64. In $d$ spatial dimensions, $\mathcal D$ sums the differences of opposite one-site circular shifts along the $d$ axes and divides the sum by $\sqrt d$.

For latent coordinate $a=0,\ldots,63$ and lag $\ell=0,\ldots,M-1$, we initialize
\begin{equation*}
    (\mathbf L_\ell)_a=0.18\exp\left(-\exp\left(\frac{4a}{63}\right)\frac{\ell}{M}\right), \quad (\mathbf I_{\ell+1})_a=(\mathbf L_\ell)_a.
\end{equation*}
The two tables are then learned independently. The spectral coefficients, local projection, and five forcing weights are initialized to zero.

\subsection{Spectral Convolution and Computational Cost}
For $\tau={\ell}/{M}$, we obtain the six temporal bases by normalizing the following functions to unit Euclidean norm over the discrete lags. The unnormalized functions are
\begin{equation*}
    1,\quad \tau,\quad \tau^2,\quad e^{-8\tau},\quad e^{-40\tau},\quad \mathbf 1_{\{\ell=0\}}.
\end{equation*}
The resulting bases in Equation~\eqref{eq:kernel} remain fixed. We zero-pad both the temporal kernel and the transformed input to length $2M$ before FFT convolution and retain the first $M$ outputs before applying the inverse spatial transform. This prevents contributions from the end of the path from wrapping around to its beginning.

With $K_{\mathrm{fft}}$ spatial modes in the real FFT, the triples $(M,N,K_{\mathrm{fft}})$ are $(50,256,129)$ for KdV, $(100,256,144)$ for Navier--Stokes, and $(50,128,65)$ for both the one-dimensional cubic reaction and KPZ equations. The temporal convolution costs $O(K_{\mathrm{fft}}M\log M)$ and the spatial transforms cost $O(MN\log N)$ per trajectory. Although the lag kernel has only $64M$ parameters, the explicit multiplication in Equation~\eqref{eq:lags} uses a $64\times M\times M$ tensor and costs $O(64M^2)$ per trajectory. Thus the current implementation retains a quadratic dependence on path length even before accounting for the physical responses and dense projections.

\subsection{Three-dimensional Implementation}\label{app:phi3-implementation}
For $\Phi^4_3$, we use the same twelve input channels, width-64 lag memory, and three residual readouts in Equation~\eqref{eq:prediction}. The spectral branch applies a three-dimensional spatial FFT and explicitly sets the inverse transform size to $17\times17\times17$ to recover the odd grid lengths. The local readout in Equation~\eqref{eq:local} may access the next two driving increments in this offline setting.

We cache $W,Z,A,C,D+E$ in FP16 using fixed scales and convert them back to FP32 when reconstructing the input channels. We compute the residual between the physical baseline and target and evaluate Equation~\eqref{eq:rel-l2} in FP32. Input normalization and residual statistics are estimated on the training split.

\section{Experimental Configurations and Reproducibility} \label{app:exp_config}
In this section, we provide supplementary experimental details to facilitate reproducibility, including benchmark configurations, network architectures and training protocols, as well as the shared architectural settings and problem-specific physical configurations of PSMO.

\subsection{Benchmark Configurations}
Table~\ref{tab:benchmark_configurations} summarizes the spatial resolutions, temporal discretizations, and dataset partitions of the seven SPDE benchmark configurations. The first six configurations contain 1,200 solution trajectories each, while the three-dimensional $\Phi^4_3$ benchmark contains 960 trajectories. All datasets are partitioned into training, validation, and test sets with a ratio of 70\%, 15\%, and 15\%, respectively.

\begin{table}[htbp]
    \centering
    \caption{
        Spatial and temporal resolutions and dataset
        partitions for the seven SPDE benchmark configurations.
        $N_x$ denotes the spatial grid size and $N_t$ denotes
        the number of prediction steps.
    }
    \label{tab:benchmark_configurations}
    \setlength{\tabcolsep}{8pt}
    \renewcommand{\arraystretch}{1.25}
    \begin{tabular}{lccccc}
        \toprule
        Benchmark & $N_x$ & $N_t$ & Train & Val & Test \\
        \midrule
        KdV (Q-Wiener)
        & $256$ & 50 & 840 & 180 & 180 \\
        KdV (Cylindrical)
        & $256$ & 50 & 840 & 180 & 180 \\
        $\Phi^4_1$ ($\sigma=0.1$)
        & $128$ & 50 & 840 & 180 & 180 \\
        $\Phi^4_1$ ($\sigma=1$)
        & $128$ & 50 & 840 & 180 & 180 \\
        KPZ ($\sigma=1,\lambda=0.5$)
        & $128$ & 50 & 840 & 180 & 180 \\
        NS (Q-Wiener)
        & $16\times16$ & 100 & 840 & 180 & 180 \\
        $\Phi^4_3$ ($J=8$)
        & $17\times17\times17$ & 256 & 672 & 144 & 144 \\
        \bottomrule
    \end{tabular}
\end{table}

\subsection{Architectural Configurations}
Table~\ref{tab:architectural_configurations} presents the architectural configurations of all neural operators across the seven SPDE benchmarks. We report the network depth, hidden width, and architecture-specific settings, including Fourier modes, attention heads, and fixed-point iterations. While the competing methods employ different architectural configurations across benchmarks, PSMO retains a single segment memory module with a hidden width of 64 throughout all experiments.

In Table~\ref{tab:architectural_configurations}, we list the Fourier mode counts along each spatial axis followed by the temporal mode count. For example, $8^3\times12$ indicates eight modes along each of the three spatial axes and twelve modes in time. For PSMO, $K_{\mathrm{fft}}$ denotes the total number of retained spatial frequencies. The KPZ configuration uses $\sigma=1$.

For the first six benchmark configurations, FNO, NORS, and DLR-Net employ temporal padding of 6 and an output MLP with a hidden width of 128. DLR-Net additionally uses a feature-map height of 2 and a latent MLP with a hidden width of 32. All GT configurations disable dropout. For the three-dimensional $\Phi^4_3$ benchmark, the competing methods are adapted to three-dimensional spatial fields. DeepONet uses pointwise temporal compression in its three-dimensional branch network with successive widths of $16$, $128$, and $64$. Across all benchmarks, the DeepONet trunk takes the $d$ spatial coordinates and time as input, giving an input dimension of $d+1$. For $\Phi^4_3$, the input is $(x,y,z,t)$ and the trunk architecture is $4\to64\to64$.

\begin{table}[htbp]
    \centering
    \caption{Architectural settings for the seven benchmark configurations in Table~\ref{tab:benchmark_configurations}.}
    \label{tab:architectural_configurations}
    \small
    \setlength{\tabcolsep}{2pt}
    \renewcommand{\arraystretch}{1.4}
    \begin{tabular*}{\linewidth}{@{\extracolsep{\fill}}llccccccc@{}}
        \toprule
        & & \multicolumn{2}{c}{KdV} & \multicolumn{2}{c}{$\Phi^4_1$}
        & KPZ & NS & $\Phi^4_3$ \\
        \cmidrule(lr){3-4}\cmidrule(lr){5-6}\cmidrule(lr){7-7}\cmidrule(lr){8-8}\cmidrule(l){9-9}
        Method & Setting & $Q$-Wiener & Cylindrical & $\sigma=0.1$ & $\sigma=1$
        & $\lambda=0.5$ & 2D & $J=8$ \\
        \midrule
        \textbf{DeepONet} & Branch depth & 3 & 3 & 3 & 4 & 3 & 3 & 3 \\
        & Trunk depth & 3 & 3 & 3 & 3 & 3 & 3 & 2 \\
        & Branch width & 128 & 128 & 512 & 128 & 128 & 128 & $16,128,64$ \\
        & Trunk width & 128 & 128 & 512 & 128 & 128 & 128 & 64 \\
        & Branch input dim. & 13,056 & 13,056 & 6,528 & 6,528 & 6,528 & 25,856 & Pointwise \\
        & Trunk input dim. & 2 & 2 & 2 & 2 & 2 & 3 & 4 \\
        \midrule
        \textbf{FNO} & Depth & 1 & 1 & 3 & 1 & 3 & 3 & 3 \\
        & Width & 32 & 32 & 32 & 32 & 32 & 32 & 12 \\
        & Fourier modes & $16^2$ & $16\times25$ & $32\times25$ & $32\times25$ & $32\times25$ & $8^3$ & $8^3\times12$ \\
        \midrule
        \textbf{GT} & Depth & 4 & 4 & 4 & 4 & 4 & 8 & 12 \\
        & Width & 64 & 64 & 64 & 64 & 64 & 64 & 32 \\
        & Attention heads & 4 & 4 & 4 & 4 & 4 & 4 & 4 \\
        & Feedforward width & 256 & 256 & 256 & 256 & 256 & 256 & 128 \\
        \midrule
        \textbf{NSPDE} & Fixed-point steps & 3 & 2 & 1 & 1 & 1 & 1 & 3 \\
        & Width & 32 & 32 & 32 & 32 & 32 & 32 & 8 \\
        & Fourier modes & $32^2$ & $32^2$ & $64\times50$ & $64\times50$ & $64\times50$ & $16^3$ & $8^3\times12$ \\
        \midrule
        \textbf{NORS} & Depth & 4 & 4 & 4 & 4 & 4 & 4 & 4 \\
        & Width & 16 & 16 & 16 & 16 & 32 & 16 & 8 \\
        & Fourier modes & $16^2$ & $16^2$ & $16^2$ & $16^2$ & $16^2$ & $8^3$ & $8^3\times12$ \\
        \midrule
        \textbf{DLR-Net} & Depth & 4 & 4 & 4 & 4 & 4 & 4 & 4 \\
        & Width & 8 & 8 & 8 & 8 & 8 & 8 & 8 \\
        & Fourier modes & $16^2$ & $16^2$ & $16^2$ & $16^2$ & $16^2$ & $8^3$ & $8^3\times12$ \\
        \midrule
        \textbf{PSMO} & Memory modules & 1 & 1 & 1 & 1 & 1 & 1 & 1 \\
        & Width & 64 & 64 & 64 & 64 & 64 & 64 & 64 \\
        & Spatial modes $K_{\mathrm{fft}}$ & 129 & 129 & 65 & 65 & 65 & 144 & 2,601 \\
        \bottomrule
    \end{tabular*}
\end{table}

\subsection{PSMO-specific Configurations}
Table~\ref{tab:psmo_shared} summarizes the shared architectural and optimization configurations of PSMO across all seven SPDE benchmarks. The core memory architecture, physical feature allocation, temporal basis functions, and local forcing window remain unchanged across different tasks. PSMO also adopts a unified optimization strategy, with only the batch size adjusted for the three-dimensional benchmark. These shared configurations allow PSMO to accommodate diverse stochastic dynamics without problem-specific redesign of its core memory mechanism.
\begin{table}[htbp]
    \centering
    \caption{Shared architectural and optimization configurations of PSMO across all seven SPDE benchmarks.}
    \label{tab:psmo_shared}
    \setlength{\tabcolsep}{12pt}
    \renewcommand{\arraystretch}{1.2}
    \begin{tabular}{lc}
        \toprule
        Hyperparameter & Value \\
        \midrule
        Number of segment memory modules & 1 \\
        Number of physical features & 12 \\
        Memory feature channels & 8 \\
        Spectral feature channels & 12 \\
        Local forcing feature channels & 8 \\
        Memory width & 64 \\
        Residual MLP & $64 \to 64 \to 64$ \\
        Activation function & SiLU \\
        Number of temporal basis functions & 6 \\
        Local forcing window size & 5 \\
        Temporal window offsets & $[-2,2]$ \\
        \midrule
        Optimizer & Adam \\
        Initial learning rate & $10^{-3}$ \\
        Minimum learning rate & $10^{-6}$ \\
        Learning rate scheduler & Cosine decay \\
        Weight decay & 0 \\
        Gradient clipping norm & 1.0 \\
        Training epochs & 1000 \\
        Random seeds & $100,200,300$ \\
        \bottomrule
    \end{tabular}
\end{table}

\end{document}